# Moran-Guided Pyramid Spatio-Temporal Graph Network for Multilevel Virtual Activity Forecasting on Web Map

Guangsheng Dong[a,b#], Wenqing Hu[c#], Xinglei Wang[b]*, Junyuan Liu[b], Hongping Zhang[d], Changcheng Kan[e,f], Tao Cheng[b], Huayi Wu[a]*

[a]State Key Laboratory of Information Engineering in Surveying, Mapping and Remote Sensing, Wuhan University, Wuhan, China, 430079;

[b]SpaceTimeLab, Department of Civil, Environmental and Geomatic Engineering, University College London, London, UK, WC1E 6BT;

[c]School of Electronic Information, Wuhan University, Wuhan, China, 430079;

[d]National Geomatics Center of China, Beijing, China, 100036;

[e]School of Urban Planning and Design, Peking University Shenzhen Graduate School, Shenzhen, China, 518055;

[f]Baidu.com Times Technology (Beijing) Co., Ltd., Beijing 100085, China;

**E-mail addresses:**

Guangsheng Dong[#]: guangshengdong@whu.edu.cn; Wenqing Hu[#]: 2024302121362@whu.edu.cn; Xinglei Wang: xinglei.wang@ucl.ac.uk; Junyuan Liu: junyuan.liu.22@ucl.ac.uk; Hongping Zhang: zhanghongping@ngcc.cn; Changcheng Kan: 2401112324@stu.pku.edu.cn; Tao Cheng: tao.cheng@ucl.ac.uk; Huayi Wu*: wuhuayi@whu.edu.cn

[#]***These authors contributed equally to this work.***

****Correspondence: Xinglei Wang & Huayi Wu***

# Abstract

Web-map interactions such as panning, zooming, and searching generate large volumes of tile requests that reflect collective spatial attention. Forecasting these requests across multiple zoom levels is useful for both virtual-activity analysis and map-service optimization, yet existing spatio-temporal models rarely exploit the deterministic hierarchy of web-map tiles or explicitly represent time-varying spatial autocorrelation. We propose **MP-STGNet**, a Moran-guided Pyramid Spatio-Temporal Graph Network for multilevel OpenStreetMap tile-access forecasting. The model uses global and local Moran’s I to characterise spatial clustering within each historical window and to condition both node representations and graph propagation. It also incorporates the native quadtree parent–child relationships between adjacent zoom levels through gated cross-scale feature fusion, while avoiding any assumption that tile-access volumes are conserved across levels. Temporal dynamics are represented using raw, trend, periodic, and residual components and modelled with dilated causal convolution and multi-order graph propagation. Experiments on 329 daily observations from Rome, Milan, Vienna, San Francisco, and Seoul, covering zoom levels 14–17, show that MP-STGNet achieves the lowest RMSE in all five cities and the lowest MAE in four. Relative to the strongest baselines, MAE and RMSE decrease by an average of 3.20% and 5.20%, respectively. Ablation results indicate that Moran guidance provides more consistent cross-city benefit, while pyramid fusion is more city- and scale-dependent.

# 1 Introduction

Web maps, such as Google Map and OpenStreetMap (OSM), reveal a dimension of geographic behaviour that physical mobility alone cannot capture. They record how people explore and seek information about places, including locations they may never visit (Aoidh et al., 2008; Xiao et al., 2010). These interactions offer evidence of geographic information demand, extending behavioural analysis beyond observed movement. We introduced the concept of virtual trajectories to characterise temporally ordered map interactions across geographic locations and viewing scales (Dong et al., 2022a; Wu et al., 2025). Each trajectory point combines longitude, latitude, map level, and timestamp (Dong et al., 2024a). Aggregating these interactions over space and time provides an operational representation of virtual activity, through which collective demand for geographic information can be examined.

Anticipating where this demand will concentrate matters for both behavioural analysis and map-service management. Forecasts can reveal the expected evolution of collective spatial attention, including broad regional concentrations and more localised patterns at finer map resolutions. They can also inform which map content should be prefetched or cached and where service resources should be allocated before requests arrive (García et al., 2013; R. Li et al., 2018b). Map tiles connect these analytical and operational concerns by recording access to defined geographic areas at specific zoom levels. Forecasting tile-access volumes therefore provides a practical way to anticipate geographic information demand across locations and viewing scales. The challenge is to capture how this demand evolves across geographically aligned resolutions while preserving the distinct activity observed at each scale.

Previous virtual-trajectory studies have addressed browsing-target extraction, segmentation, uncertainty-aware preference mining, and domain classification (Dong et al., 2022a, 2022b, 2024a, 2025). Aggregated requests have also supported analysis of geographic attention and activity changes under policy interventions (Dong et al., 2024b; Fisher, 2007). Predictive Web GIS research already anticipates request regions, hotspot tiles, and platform access loads (García et al., 2013; R. Li et al., 2018b). The present problem extends these tasks to joint prediction of tile-level access volumes across multiple future steps and zoom levels. Its central difficulty is to capture changing spatial relationships while retaining the geographic correspondence and distinct activity patterns of different resolutions.

Graph-based spatio-temporal forecasting provides a foundation for this task. Diffusion-based recurrent models combine temporal modelling with spatial propagation (Y. Li et al., 2018), and adaptive adjacency matrices learn dependencies that the predefined graph leaves out (Wu et al., 2019). Later work handles dependencies that change with observed conditions through pattern-aware dynamic adjacency (Wang et al., 2020), adaptive multi-view graphs (Zhang et al., 2024), attention (Jiang et al., 2023), and expert routing (Lee and Ko, 2024). Multiscale and hierarchical representations further capture multiple temporal granularities (Sang et al., 2024), regional interactions (Xie et al., 2024), and attribute-level dependencies (Zhou et al., 2025). Translating these advances to multilevel web-map activity nevertheless requires addressing two complementary forms of spatial structure.

The first is the evolving spatial organisation of observations within each zoom level. Neighbouring tiles can exhibit similar activity, while local observations may contrast with their surroundings. Geographic adjacency and learned connectivity describe relationships through which information can propagate; spatial-autocorrelation statistics characterise the distribution being propagated. Global Moran’s I measures overall spatial autocorrelation, whereas local Moran statistics describe neighbourhood agreement and discordance at individual locations (Anselin, 1995; MORAN, 1950). A high-access tile surrounded by similarly high values and an isolated high-access tile may require different neighbourhood context, even when their geographic connectivity is identical. Dynamic models may encode these patterns implicitly, but explicit statistics offer interpretable descriptors of the current spatial state. Computed from historical observations, they can complement learned dependencies. The challenge is to use this information to regulate spatial representations and propagation as activity patterns change.

The second is the deterministic geographic hierarchy between zoom levels. Map tiles form a quadtree, with each parent covering four spatially aligned children at the next finer level. These relationships differ from hierarchies produced through node clustering, receptive-field expansion, or attribute-level modelling (Mu et al., 2025; Xie et al., 2024; Zhou et al., 2025). A learned graph can capture cross-level correlations, but does not inherently encode the known containment structure. Moreover, geographic containment does not imply additive access volumes: requesting a parent tile does not entail requesting its child tiles. Different levels may share broad temporal drivers and spatial concentrations, but their observed intensities can vary with scale-dependent browsing behaviour. Cross-level modelling must therefore exchange useful regional and local context while preserving scale-specific activity.

We investigate whether explicit spatial-state information and native geographic containment improve joint forecasting beyond geographic adjacency and adaptive graph learning alone. We propose the Moran-guided Pyramid Spatio-Temporal Graph Network (MP-STGNet) to incorporate both structures into multilevel OSM tile-access prediction. Global and local Moran statistics condition node representations and graph propagation, while a pyramid pathway exchanges hidden features through parent–child relationships. Gated residual fusion regulates the contribution of cross-level context. The model combines these spatial mechanisms with temporal features derived from raw access volumes, trends, periodicity, and residual variation. Temporal convolutions and graph propagation jointly generate multi-step forecasts, with all inputs constructed from observations available before the forecast origin.

The evaluation uses 329 consecutive daily observations from Rome, Milan, Vienna, San Francisco, and Seoul at zoom levels 14–17. Each city is evaluated independently using chronological partitions, with 28 historical days used to predict the following 7 days. We compare MP-STGNet against representative spatio-temporal forecasting baselines and conduct input-matched experiments to distinguish the benefits of the proposed architecture from those of additional temporal features. We further perform ablation experiments to examine the individual contributions of Moran-guided spatial modelling and pyramid fusion.

This study makes three main contributions:

- We propose a multilevel, multistep forecasting framework that explicitly incorporates the native parent–child relationships of OSM tiles as geographic priors, while preserving the independence of access volumes across zoom levels.
- We develop a Moran-guided spatial mechanism that uses evolving global and local spatial autocorrelation to adapt node representations and graph propagation to changing spatial activity patterns.

- We conduct a systematic evaluation across five cities, multiple zoom levels, and forecasting horizons. Through input-matched comparisons and retrained ablation experiments, we assess the respective contributions of temporal features, Moran guidance, and pyramid fusion to forecasting performance.

# 2 Related work

## 2.1 Virtual trajectories and virtual activity

Early research examined mouse movements, navigation patterns, and eye movements to understand map use and geospatial interests (Aoidh et al., 2008; Çöltekin et al., 2009; McArdle et al., 2015; Tahir et al., 2011). Building on this background, we introduced the concept of virtual trajectories to characterise users’ spatiotemporal interactions with public map service platforms (Dong et al., 2022a), subsequently developing a broader conceptual framework (Wu et al., 2025). A virtual trajectory is a temporally ordered sequence of points represented by longitude, latitude, map level, and timestamp. Map levels produce a pyramidal spatial structure, while tile coverage introduces scale-dependent spatial uncertainty (Dong et al., 2024a).

Individual virtual trajectory analysis has addressed browsing target extraction, interest discovery, and domain classification. Hierarchical browsing structures support target extraction (Dong et al., 2022a), while spatial co-occurrence modelling connects browsing records with geographic semantics (Dong et al., 2022b). Spatial segmentation and semantic matching further improve analysis of complex trajectories under spatial uncertainty (Dong et al., 2024a). Integrating browsing operations with spatial and semantic features supports multi-domain classification (Dong et al., 2025).

At the collective level, imagery-access visualisation, map-search analysis, and service-log analysis reveal geographic attention and aggregate demand (Fisher, 2007; Wang et al., 2014; Xiao et al., 2010). Aggregating tile requests by location and time provides an operational measure of virtual activity. Such frequencies have been used to examine changes under COVID-19 interventions and their relationship with physical-activity indicators (Dong et al., 2024b).

Predictive Web GIS research has also supported prefetching and resource allocation. Existing methods use access popularity to anticipate requests (Li et al., 2012), neural networks to predict future request regions (García et al., 2013), and temporal distributions to predict hotspot tiles (R. Li et al., 2018a). Hierarchical decomposition of temporal components further supports platform access-load forecasting (R. Li et al., 2018b).

The present study jointly forecasts tile-access volumes across multiple future time steps and zoom levels. Its focus is information exchange through geographic containment between levels, alongside spatial dependencies within each level. Because requests at different zoom levels represent distinct browsing events, parent access counts need not equal summed child counts. The modelling challenge is therefore to connect geographically aligned levels while preserving scale-specific activity.

## 2.2 Spatio-temporal forecasting

Spatio-temporal forecasting predicts future observations by modelling temporal dynamics and dependencies among spatial units. This task is situated within broader advances in geospatial intelligence and spatial big data analytics (Huang and Wang, 2020; Li et al., 2020).

Representative graph models combine complementary spatial and temporal mechanisms. DCRNN couples diffusion convolution with recurrent sequence modelling (Y. Li et al., 2018).

ASTGCN introduces spatial–temporal attention and periodic branches (Guo et al., 2019), while Graph WaveNet combines adaptive adjacency learning with dilated causal convolution (Wu et al., 2019). These approaches establish foundations for modelling observed and latent spatial dependencies.

Subsequent research has increasingly emphasised context-dependent spatial and temporal relationships. Wang et al. (2020) introduced pattern-aware adjacency matrices into graph convolution to capture dynamic non-local spatial correlations. AdpSTGCN further explores adaptive spatial modelling by integrating multi-view feature graphs with adaptive graph convolution (Zhang et al., 2024). Beyond graph convolution, PDFormer employs spatial attention to capture dynamic short- and long-range dependencies while accounting for propagation delays (Jiang et al., 2023). TESTAM adopts a complementary approach by adaptively routing inputs among temporal, static-graph, and dynamic-graph experts to accommodate different traffic conditions (Lee and Ko, 2024). These studies demonstrate a growing emphasis on flexible spatial dependency modelling under changing spatio-temporal conditions.

Alongside adaptive dependency learning, another research direction explores how spatio-temporal relationships can be represented across multiple scales. DmgSTGAT constructs point-, hour-, day-, and sensor-level representations (Sang et al., 2024). Geographical and semantic graphs have also been combined with temporal learning in the time and frequency domains (Hu et al., 2024), while DS-STGCN models dynamic dependencies across multiple scales (Gao et al., 2024). Hierarchical approaches include HSeq2Seq, which constructs coarsened regional graphs through spatio-temporal clustering (Xie et al., 2024); HMSTGCN, which fuses spatial–temporal features across receptive-field scales (Mu et al., 2025); and HSDGNN, which models dependencies at attribute and variable levels (Zhou et al., 2025). These approaches demonstrate the value of multiscale representations, but their hierarchies differ from the deterministic geographic containment linking parent and child tiles in a web-map pyramid.

A complementary issue concerns explicit representation of spatial autocorrelation. Adaptive graphs and attention can implicitly reflect changing spatial configurations, whereas global and local Moran statistics provide interpretable measures of overall spatial autocorrelation and local association patterns, including clustering and spatial discordance (Anselin, 1995; MORAN, 1950). Incorporating these observation-based statistics alongside learned connectivity offers a distinct way to condition spatial propagation.

Multilevel web-map activity forecasting therefore presents two coupled challenges: capturing the time-varying spatial organisation of activity within each zoom level, and modelling dependencies between geographically corresponding tiles across levels. Although the tile pyramid defines deterministic spatial containment, access volumes at different levels are non-additive and retain scale-specific patterns. The central challenge is to account for both evolving within-level spatial dependence and cross-level geographic correspondence while modelling temporal dynamics across multiple forecasting horizons.

# 3 Problem definition

User interactions with web maps, such as panning, zooming, and switching between locations, reflect browsing activity across geographic space. When large numbers of requests are aggregated over spatial units and time intervals, they form a measure of virtual activity. In this study, tile access volume is used as a proxy for the intensity of collective spatial attention. We therefore formulate OSM tile-access forecasting as a multivariate spatio-temporal forecasting problem with a hierarchical spatial structure.

We focus on virtual activity at the urban scale. At relatively low zoom levels, a city is represented by only a small number of tiles, which limits the ability to resolve intra-urban spatial variation. At higher zoom levels, spatial resolution increases rapidly, but individual tile-access series become progressively sparser. To balance spatial resolution, data density, and continuity across adjacent levels, we consider four consecutive OSM zoom levels, $\mathcal{Z} = \{14,15,16,17\}$. For each zoom level $z \in \mathcal{Z}$, let $\boldsymbol{X}_t^{z} \in \mathbb{R}^{H_z \times W_z \times C}$ denote the observed tile features at time step $t$, where $H_z$ and $W_z$ are the numbers of tile rows and columns at zoom level $z$, respectively, and $C$ is the number of input features associated with each tile. The observations across all zoom levels at time $t$ are represented as $\boldsymbol{X}_t = \left\{\boldsymbol{X}_t^{(z)} \mid z \in \mathcal{Z}\right\}$.

Given a historical window of $P$ time steps, $\boldsymbol{X}_{t-P+1:t} = \{\boldsymbol{X}_{t-P+1}, \ldots, \boldsymbol{X}_t\}$, the objective is to predict tile access volumes for the following $Q$ time steps.

The multilevel tile system contains two distinct types of spatial relationship. **Within-level relationships** describe spatial proximity between tiles at the same zoom level. **Cross-level relationships** arise from the OSM quadtree structure: each tile at zoom level $z$ is spatially aligned with four child tiles at zoom level $z + 1$. We denote the collection of known within-level and cross-level spatial relationships by $\mathcal{G}$.

These two forms of spatial structure have different meanings. Within-level relationships capture interactions between locations represented at the same spatial resolution, whereas cross-level relationships describe the nested representation of the same geographic space at different resolutions. Tile requests at different zoom levels are generated independently, and the access volume of a parent tile is not constrained to equal the sum of the access volumes of its four children.

Let the future ground-truth access volumes be

$$\left\{\boldsymbol{Y}_{t+1}^{z}, \ldots, \boldsymbol{Y}_{t+Q}^{z} \mid z \in \mathcal{Z}\right\}.$$

The forecasting objective is to learn a parameterised function $f_\theta$ such that

$$\boldsymbol{Y}_{t+1:t+Q} = f_\theta \ \boldsymbol{X}_{t-P+1:t}, \mathcal{G})$$

where $\hat{\boldsymbol{Y}}_{t+1:t+Q}$ denotes the predicted multilevel tile access volumes and $\theta$ represents the learnable model parameters.

The resulting problem requires the forecasting model to capture three forms of dependence simultaneously: temporal dynamics in tile activity, spatial dependencies within each zoom level, and parent–child interactions across adjacent zoom levels. The following section introduces MP-STGNet, which is designed to model these dependencies jointly.

# 4 Methodology

## 4.1 Overall architecture of MP-STGNet

Multilevel OSM tile-access data exhibit three interrelated characteristics. First, their temporal dynamics contain an underlying trend, recurrent weekly patterns, and short-term fluctuations. Second, tiles within the same zoom level often exhibit spatial clustering together with local outliers. Third, adjacent zoom levels are connected through deterministic parent–child relationships, forming a nested spatial hierarchy. Effective multilevel forecasting therefore requires not only conventional temporal and spatial modelling, but also sensitivity to the spatial-autocorrelation state of the current historical window and explicit use of the structural relationships between geographic resolutions. To address these requirements, we propose the **Moran-guided Pyramid Spatio-Temporal Graph Network (MP-STGNet)** for joint forecasting of OSM tile access volumes across multiple zoom levels.

The parent–child mapping between adjacent zoom levels is an intrinsic structural property of OSM tiles. Figure 1 illustrates this hierarchy using Milan as an example, showing zoom levels 14–17 over the same geographic extent and observation date. Broad hotspot patterns remain visible across levels, while finer resolutions reveal increasingly localised spatial variation. This pattern suggests that coarse levels provide regional background information, whereas finer levels retain scale-specific local detail. Figure 2 is intended to illustrate spatial alignment and resolution differences; the statistical strength and predictive value of cross-level relationships are evaluated separately in the subsequent experiments sections.

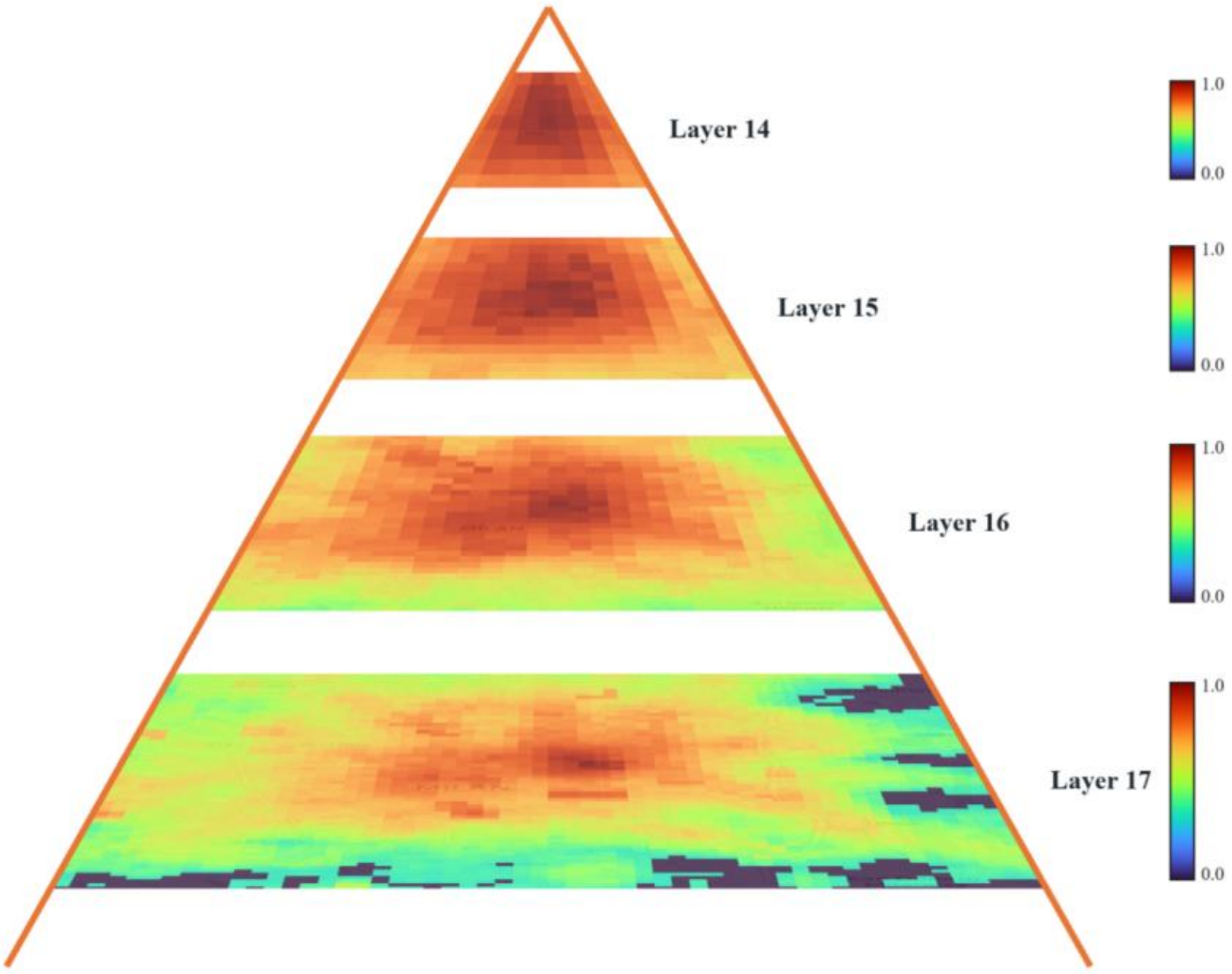

Figure 1. Multilevel OSM tile-access pyramid for Milan. Zoom levels 14–17 are arranged from coarse to fine spatial resolution over the same geographic extent and observation date. Values are transformed and normalised independently within each level, without spatial smoothing; colours indicate relative access intensity within zoom levels.

As illustrated in Figure 2, MP-STGNet consists of four main components: causal temporal input representation, Moran-guided spatial modelling, pyramid cross-scale fusion, and spatio-temporal forecasting blocks. The temporal representation organises complementary patterns in the historical signal; the Moran-guided module uses the spatial autocorrelation state of the current historical window to modulate both node representations and graph propagation; the pyramid module exchanges information between geographically aligned tiles at adjacent zoom levels; and the forecasting blocks jointly model temporal and within-level spatial dependencies before generating multi-step predictions.

For each tile, the historical access series is decomposed into four causal temporal components: the raw observation, trend, periodic component, and residual component. These are concatenated to form the temporal input representation:

$$\boldsymbol{X}_{\text{feat}} = \text{Concat}\left(\boldsymbol{X}_{\text{raw}}, \boldsymbol{X}_{\text{trend}}, \boldsymbol{X}_{\text{periodic}}, \boldsymbol{X}_{\text{residual}}\right), \tag{1}$$

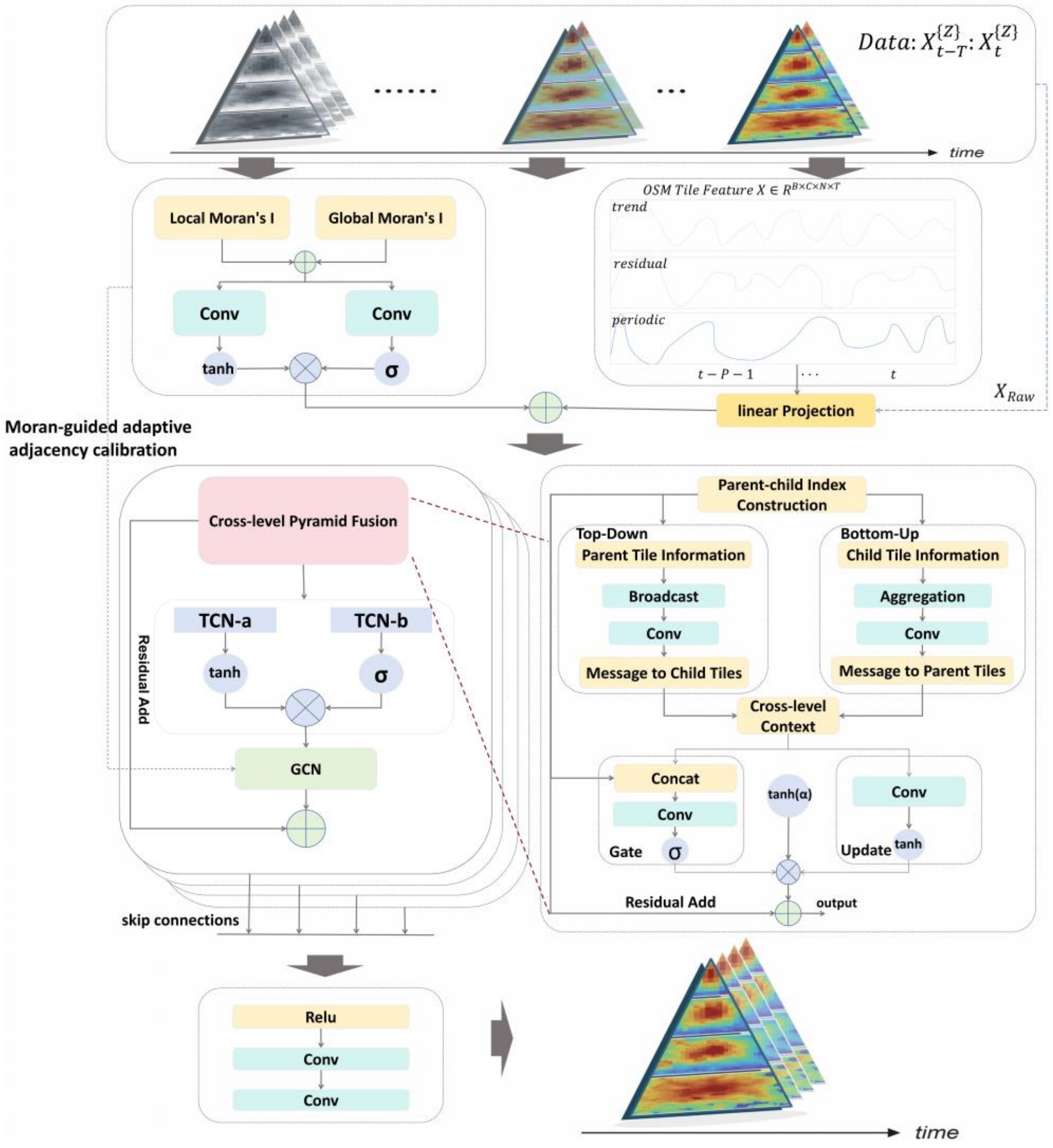

Figure 2. Overall model architecture of MP-STGNet.

where $\boldsymbol{X}_{\text{residual}} = \boldsymbol{X}_{\text{raw}} - \boldsymbol{X}_{\text{trend}} - \boldsymbol{X}_{\text{periodic}}$. Here, $\boldsymbol{X}_{\text{raw}}$ preserves the observed access intensity, $\boldsymbol{X}_{\text{trend}}$ represents low-frequency temporal variation, $\boldsymbol{X}_{\text{periodic}}$ captures recurrent behaviour at the corresponding historical period, and $\boldsymbol{X}_{\text{residual}}$ retains the remaining short-term variation. All components are constructed causally using only observations available at or before the current time step. The purpose of this representation is to reduce the mixing of distinct temporal patterns

The tiles at each zoom level is then flattened into a sequence of nodes. Node sequences from all zoom levels are concatenated. Each node's zoom-level membership, grid coordinates, and parent–child indices, are explicitly retained. The four-channel input is projected into a shared hidden space to obtain the initial node representation.

Within each zoom level, a static adjacency matrix represents stable geographic neighbourhood relationships between tiles, while a learnable adjacency component captures latent dependencies that cannot be expressed by fixed geographic connectivity alone. The Moran-guided module subsequently uses global and local spatial autocorrelation statistics to enhance the node representations and calibrate the structure of the graph propagation. In parallel, the pyramid module uses deterministic OSM parent–child indices to exchange information between adjacent zoom levels in the hidden feature space. Because tile requests at different zoom levels arise from separate user interactions, no additive constraint is imposed between parent and child access volumes.

The fused representation is passed to a stack of spatio-temporal forecasting blocks. For the $l$-th block, with input representation $\boldsymbol{H}^{l}$, gated dilated causal convolution is applied as

$$\boldsymbol{Z}^{l} = \tanh\left(\boldsymbol{\Theta}_{f}^{l} * \boldsymbol{H}^{l}\right) \odot \sigma\left(\boldsymbol{\Theta}_{g}^{l} * \boldsymbol{H}^{l}\right), \tag{2}$$

where $*$ denotes dilated causal convolution; $\boldsymbol{\Theta}_{f}^{l}$ and $\boldsymbol{\Theta}_{g}^{l}$ are learnable convolutional parameters of the filter branch and the gating branch, respectively; $\sigma \cdot$ is the sigmoid activation, and $\odot$ denotes element-wise multiplication. The gated temporal convolution follows the successful design used in Graph WaveNet (Wu et al., 2019).. The filter branch extracts candidate temporal features through dilated causal convolution, while the sigmoid gating branch adaptively regulates their contribution, enabling selective propagation of informative temporal patterns before subsequent spatial modelling. Multi-order graph propagation is then used to aggregate within-level spatial information. Residual connections preserve local representations across successive blocks, while skip connections collect features from different network depths. The prediction head ultimately restores the unified node representation to the corresponding zoom-level grids and produces forecasts for all future time steps.

## 4.2 Moran-Guided Spatial Autocorrelation Modelling

Tile access volumes within a given zoom level commonly exhibit spatial clustering, together with local deviations around hotspot boundaries and isolated locations. A static adjacency matrix indicates whether tiles are geographically connected, while a learnable adjacency matrix can capture latent dependencies from historical data (Wu et al., 2019). However, these structures primarily describe **which nodes may be related**; they do not explicitly indicate whether the activity observed in the current historical window is clustered, dispersed, or locally anomalous. We therefore introduce global and local Moran’s I as time-varying spatial-state descriptors and use them through two complementary pathways: node feature enhancement and graph propagation calibration.

For zoom level $z$, let $x_{i,t}^{z}$ denote the access volume of tile $i$ at time $t$, and the centred access value is computed:

$$\tilde{x}_{i,t}^{z} = x_{i,t}^{z} - x_t^{z} \tag{3}$$

where

$$x_t^{z} = \frac{1}{N_z} \sum_{i=1}^{N_z} x_{i,t}^{z} \tag{4}$$

is the mean access volume across all $N_z$ tiles at zoom level $z$.

Let $\mathbf{W}^{z} = \left[ w_{ij}^{z} \right]$ denote the within-level spatial weight matrix, and define $S_0^{z} = \sum_i \sum_j w_{ij}^{z}$.

The global Moran’s I at time $t$ is then

$$I_{G,t}^{z} = \frac{N_z}{S_0^{z}} \frac{\sum_i \sum_j w_{ij}^{z} \tilde{x}_{i,t}^{z} \tilde{x}_{j,t}^{z}}{\sum_i \left( \tilde{x}_{i,t}^{z} \right)^2 + \varepsilon} \tag{5}$$

where $\varepsilon$ is a small constant introduced for numerical stability. $I_{G,t}^{z}$ characterises the overall degree of spatial autocorrelation at the current zoom level and time step.

Global Moran’s I can summarise the overall spatial state but does not identify local spatial differences. We therefore also compute the local Moran statistic for each tile:

$$I_{i,t}^{z} = \frac{\tilde{x}_{i,t}^{z}}{m_{2,t}^{z} + \varepsilon} \sum_j w_{ij}^{z} \tilde{x}_{j,t}^{z}, \tag{6}$$

where

$$m_{2,t}^{z} = \frac{1}{N_z} \sum_i \left( \tilde{x}_{i,t}^{z} \right)^2 \tag{7}$$

The local statistic indicates the degree to which an individual tile agrees with, or deviates from, its spatial neighbourhood. Global Moran’s I therefore provides a level-wide spatial context, while local Moran statistics preserve node-specific variation.

Let

$$\boldsymbol{I}_{L,t}^{z} = \left[ I_{1,t}^{z}, \ldots, I_{N_z,t}^{z} \right]^{\top} \tag{8}$$

denote the vector of local Moran statistics. The global value is broadcast to all nodes and concatenated with the local statistics:

$$\boldsymbol{M}_t^{\,z} = \mathrm{Concat}\left(\mathbf{I}_{L,t}^{\,z}, I_{G,t}^{\,z}\mathbf{1}_{N_z}\right) \tag{9}$$

Repeating this calculation for every time step in the historical window produces Moran features $\boldsymbol{M}$ aligned with the temporal and node dimensions of the model input. As a result, Moran features are not fixed spatial attributes; they vary dynamically with the observed spatial distribution of the tile activity.

**Moran-guided feature enhancement**: The first pathway injects the Moran state into the node representation. Let $H_0$ denote the base hidden representation obtained after the input projection. The Moran-enhanced representation is

$$\boldsymbol{H}_0 \leftarrow \boldsymbol{H}_0 + \tanh\left(\mathrm{Conv}_p\ \boldsymbol{M}\ \right) \odot \sigma\left(\mathrm{Conv}_g\ \boldsymbol{M}\ \right), \tag{10}$$

where $\mathrm{Conv}_p\ \cdot$ maps the Moran features to a candidate enhancement and $\mathrm{Conv}_g\ \cdot$ generates the corresponding gate. The gated residual formulation allows the contribution of spatial autocorrelation information to vary across nodes and time steps while preserving the original temporal representation when the Moran signal contributes little additional information.

**Moran-guided graph calibration**: The second pathway uses Moran information to modify graph propagation. A data-driven adjacency matrix $A_{\mathrm{adp}}$ is first generated from learnable node representations. In parallel, the local Moran state is combined with the predefined spatial adjacency to construct a Moran-calibrated spatial matrix:

$$\boldsymbol{A}_{M,t} = \mathscr{C}\left(\boldsymbol{A}_{\mathrm{static}}, \boldsymbol{I}_{L,t}\right), \tag{11}$$

where $\mathscr{C}\ \cdot$ denotes a calibration function that adjusts edge weights within the predefined spatial support according to the current local Moran state.

The final adaptive propagation matrix is

$$\boldsymbol{A}_{\mathrm{final},t} = \ 1 - \lambda\ \boldsymbol{A}_{\mathrm{adp}} + \lambda \boldsymbol{A}_{M,t}\,, \tag{12}$$

where $\lambda \in [0,1]$ controls the relative contributions of the learned dependency structure and the Moran-based spatial state. This formulation preserves latent relationships learned from the training data while allowing graph propagation to respond to changes in the spatial organisation of the current historical window.

For temporal features $\boldsymbol{Z}$, multi-order graph propagation is expressed as

$$\boldsymbol{H}_G = \sum_{\boldsymbol{A} \in \mathscr{A}} \sum_{k=0}^{K} \boldsymbol{A}^k \boldsymbol{Z} \boldsymbol{\Theta}_{\boldsymbol{A},k}, \tag{13}$$

with $\mathcal{A} = \{\mathbf{A}_{\mathrm{static}}, \mathbf{A}_{\mathrm{final}}\}$, where $K$ is the maximum propagation order and $\boldsymbol{\Theta}_{\boldsymbol{A},k}$ is the learnable transformation associated with support matrix $\boldsymbol{A}$ and propagation order $k$.

The static adjacency provides stable within-level geographic structure, whereas $\boldsymbol{A}_{\text{final}}$ combines learned dependencies with the current spatial-autocorrelation state. Moran guidance therefore acts through two distinct but complementary pathways: the feature pathway controls how spatial-state information enters the node representation, while the propagation pathway controls how the same state modifies information exchange between nodes.

## 4.3 Pyramid cross-scale fusion

OSM organises map tiles using a quadtree structure. For adjacent zoom levels, each tile at level $z$ has a deterministic spatial correspondence with a $2 \times 2$ group of four child tiles at level $z + 1$. Coarse tiles cover larger geographic areas and represent regional scale activity, whereas finer tiles provide greater spatial resolution and reveal more localised hotspots and low-activity areas. Multilevel tile access data can therefore be viewed as observations of the same urban space at different spatial resolutions.

Simply concatenating nodes from different zoom levels allows them to be processed within a shared network, but it does not guarantee that the model will recognise the deterministic spatial containment relationship between parent and child tiles. A learnable graph may capture some cross-level correlations, but such relations are not constrained to respect the actual geographic hierarchy. MP-STGNet therefore introduces a pyramid cross-scale fusion module that explicitly encodes the OSM parent–child mapping as a structural prior.

Importantly, the parent–child relationship is geometric. Tile requests at different zoom levels are generated independently: accessing a parent tile does not imply that all four child tiles are simultaneously requested.

MP-STGNet therefore does not impose any additive or consistency constraint on the observed access volumes. Instead, cross-scale dependencies are learned in the hidden feature space.

Let $\boldsymbol{H}^{l}$ denote the input representation to the $l$-th spatio-temporal block. For node $i$, let $\mathcal{N}_P \; i$ denote the set of nodes at adjacent zoom levels that have a direct parent–child relationship with $i$. Its cross-scale context is defined as

$$\boldsymbol{C}_i^{\,l} = \frac{1}{|\mathcal{N}_P \; i \,|} \sum_{j \in \mathcal{N}_P \; i} \phi_P \left( \boldsymbol{H}_j^{\,l} \right), \tag{14}$$

where $\phi_P \; \cdot$ is a learnable cross-scale feature transformation that maps node representations from different zoom levels into a common hidden space.

Mean aggregation is used to reduce differences in feature magnitude caused by the unequal number of cross-level neighbours. For example, a parent node may be associated with four child nodes, whereas a child has only one direct parent at the adjacent coarser level. When no valid cross-level neighbour exists, the corresponding context is set to zero. Applying the operation to all nodes produces the cross-scale context tensor $\boldsymbol{C}^{\,l}$.

Although parent–child relationships are deterministic, their predictive relevance need not be equally strong across all cities, nodes, or historical windows. Directly adding cross-scale information could cause coarse regional patterns to overwhelm local variation or allow fine-scale noise to propagate across levels. MP-STGNet therefore uses gated residual fusion.

The cross-scale context is first transformed into a candidate update: $\boldsymbol{U}^{l} = \tanh\left(\phi_C(\boldsymbol{C}^{l})\right)$.

A gate is then computed from the current node representation, cross-scale context, and Moran spatial state: $\boldsymbol{G}^{l} = \sigma\left(\phi_G(\boldsymbol{H}^{l} \parallel \boldsymbol{C}^{l} \parallel \boldsymbol{M})\right)$, where $\parallel$ denotes feature concatenation and $\boldsymbol{M}$ is the Moran spatial-state representation defined in Section 4.2.

The fused representation is

$$\boldsymbol{H}^{l} \leftarrow \boldsymbol{H}^{l} + \tanh \alpha \; \boldsymbol{G}^{l} \odot \boldsymbol{U}^{l}, \tag{15}$$

where $\alpha$ is a learnable global fusion coefficient.

The residual connection preserves the original node representation, while the gate controls the amount of cross-scale information introduced for different nodes and spatial states. The Moran features additionally allow the strength of cross-scale fusion to depend on the current spatial organisation of access activity.

The pyramid module is applied at the entrance of each spatio-temporal block, ensuring that subsequent temporal convolution and graph propagation operate on representations that already contain neighbouring-scale context. Within-level graph propagation and cross-level pyramid fusion are therefore assigned distinct roles: the former models relationships between locations at the same spatial resolution, while the latter explicitly models spatial correspondence between different resolutions.

Unlike multiscale approaches based on node clustering, graph coarsening, or enlarged graph-convolution receptive fields, the hierarchy used here is directly inherited from the OSM tile system. Its boundaries and parent–child relationships are known a priori and have explicit geographic meaning. The purpose of the pyramid module is therefore not simply to introduce additional node connections, but to convert the native geographic containment structure of web-map tiles into learnable cross-scale context.

## 4.4 Multi-Step Forecasting and Model Optimisation

After the final spatio-temporal block, skip representations collected from different network depths are aggregated and passed to the prediction head. Let $\boldsymbol{H}_{\text{skip}}$ denote the aggregated skip representation. The prediction in the unified node space is obtained as

$$\hat{\boldsymbol{Y}} = \text{Conv}_{\text{out}}\left(\sigma\left(\text{Conv}_{\text{skip}}\left(\boldsymbol{H}_{\text{skip}}\right)\right)\right), \tag{16}$$

where $\text{Conv}_{\text{skip}} \cdot$ combines features collected from different network depths and $\text{Conv}_{\text{out}} \cdot$ maps the hidden representation to the $Q$-step forecasting dimension. The model directly predicts all future time steps rather than applying recursive prediction, thereby avoiding sequential error accumulation during multi-step inference.

The unified prediction is then divided according to the node-index ranges associated with each zoom level:

$$\hat{\boldsymbol{Y}}_{t+1:t+Q} = \left\{\hat{\boldsymbol{Y}}^{z}_{t+1:t+Q} \mid z \in \mathcal{Z}\right\}. \tag{17}$$

This operation restores the zoom-level membership and two-dimensional spatial arrangement of the nodes without modifying the predicted values themselves. MP-STGNet can therefore generate forecasts for all zoom levels and all $Q$ future time steps in a single forward pass.

The model is trained end-to-end by minimising the discrepancy between predicted and observed tile access volumes:

$$\theta^{*} = \underset{\theta}{\arg\min}\ \mathcal{L}\left(\hat{\boldsymbol{Y}}_{t+1:t+Q}, \boldsymbol{Y}_{t+1:t+Q}\right), \tag{18}$$

where $\theta$ contains all learnable parameters in the input projection, Moran-guided module, pyramid fusion module, spatio-temporal forecasting blocks, and output head.

Using mean absolute error as the training loss,

$$\mathcal{L}_{\mathrm{MAE}} = \frac{1}{Q \sum_{z \in \mathcal{Z}} N_z} \sum_{q=1}^{Q} \sum_{z \in \mathcal{Z}} \sum_{i=1}^{N_z} \left| \hat{y}^{z}_{i,t+q} - y^{z}_{i,t+q} \right|. \tag{19}$$

Here, $N_z$ denotes the number of tiles at zoom level $z$, while $y^{z}_{i,t+q}$ and $\hat{y}^{z}_{i,t+q}$ denote the observed and predicted access volumes, respectively, for tile $i$ at forecast step $q$.

This joint objective allows all zoom levels to contribute to the same optimisation process. The Moran spatial state, cross-scale parent–child context, and spatio-temporal representations are therefore learned jointly under the final forecasting objective. During training, all input features and spatial statistics are constructed exclusively from the historical window. During inference, only the preceding $P$ observations are required to generate forecasts for the next $Q$ time steps.

# 5 Experiments and Results

## 5.1 Data and Experimental Setup

### 5.1.1 Data

The experiments were conducted using OSM tile-access data from five cities: **Rome, Milan, Vienna, San Francisco, and Seoul**. For each city, the dataset contains 329 consecutive daily observations from June 2023 to April 2024 and covers four consecutive zoom levels, 14–17. The total numbers of tile nodes across the four levels are 6,120 for Rome, 4,760 for Milan, 6,800 for Vienna, 5,950 for San Francisco, and 3,060 for Seoul. Because the cities differ substantially in spatial extent, node count, and access patterns, models were trained and evaluated separately for each city, and all results are reported on a city-by-city basis.

The four zoom levels are organised according to the native OSM tile hierarchy. Lower zoom levels contain fewer tiles covering larger geographic areas and therefore represent relatively coarse regional activity, whereas higher zoom levels divide the same study area into progressively finer spatial units. Each parent tile at zoom level $z$ corresponds to four spatially aligned child tiles at zoom level $z + 1$. As noted previously, this relationship represents geographic containment: tile requests at different zoom levels are generated independently, and the access volume of a parent tile is not constrained to equal the sum of its four children.

Figure 3 presents the daily access-volume series for zoom levels 14–17 in each city, together with the corresponding overall series. The series for each zoom level is obtained by summing the daily access counts of all tiles at that level, while the overall series is the sum of the four level-specific totals. This aggregate is used only to describe the overall scale of requests across zoom levels and should not be interpreted as a conservation-based decomposition of a single access volume.

Across the five cities, the time series exhibit recurring fluctuations, changes in long-term activity level, and occasional local peaks. At the same time, the magnitude and variability of these patterns differ considerably between cities. Different zoom levels within the same city often show broadly synchronous temporal changes, suggesting shared temporal drivers, while retaining differences in peak magnitude and short-term variation. This combination of common temporal behaviour and level-specific variation motivates the use of multilevel inputs and cross-scale information exchange.

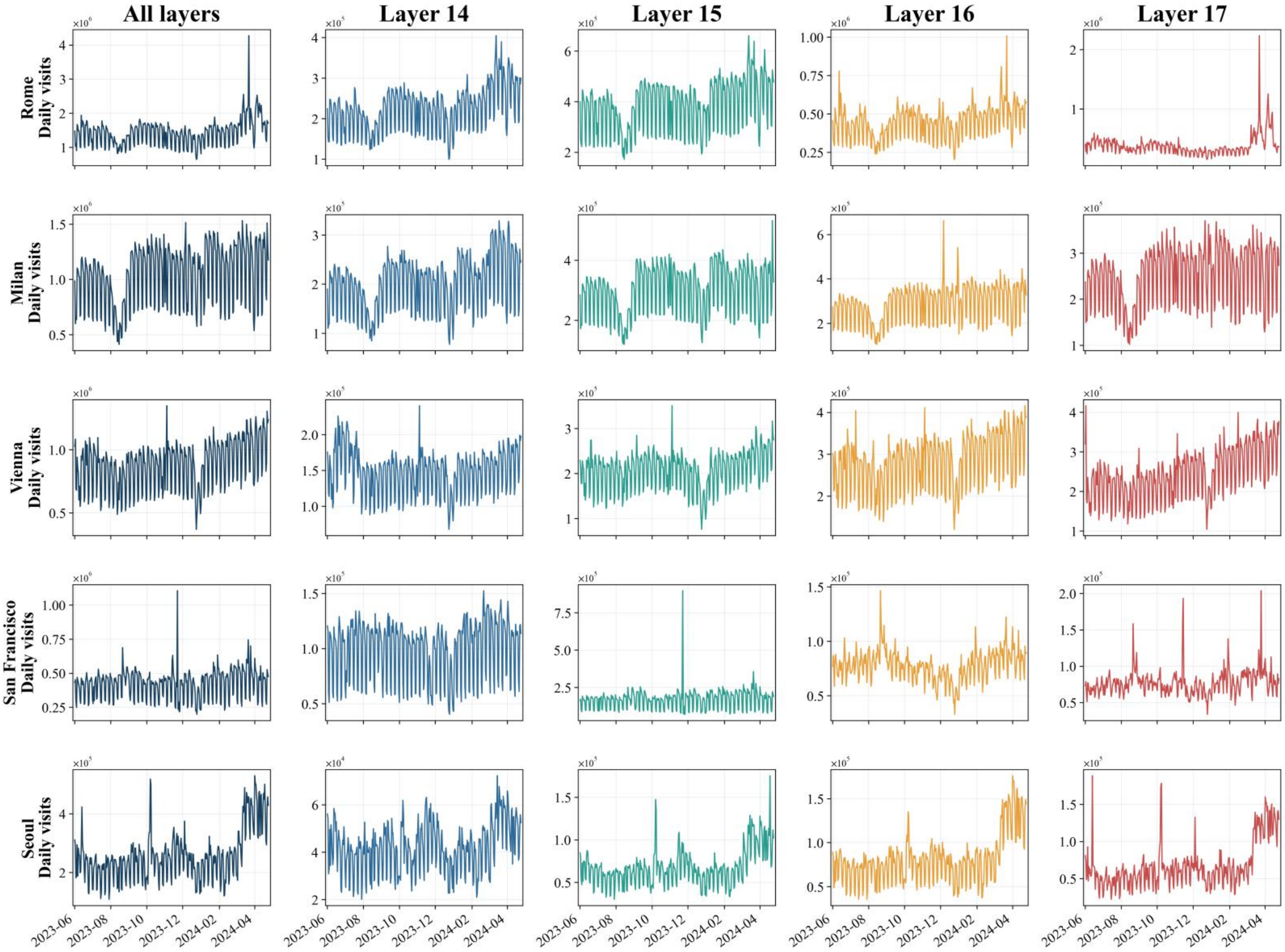

Figure 3. Daily OSM tile-access volumes across five cities and zoom levels 14–17

To quantify temporal dependence, lag-1 and lag-7 Pearson correlations were calculated for each of the 20 city–zoom-level series. Table 1 reports the median and interquartile range across the four zoom levels of each city, together with the corresponding statistics across all 20 series. The overall median lag-1 correlation is **0.543**, whereas the median lag-7 correlation reaches **0.770**, indicating both short-term continuity and pronounced weekly recurrence in tile-access activity.

MP-STGNet represents each historical series using raw, trend, periodic, and residual components. Descriptive analysis shows that the median correlation between the raw series and its causal 7-day trend component is **0.554**, indicating that the trend preserves substantial low-frequency information without simply reproducing the original sequence. After removing the trend and weekly periodic components, the median ratio of residual standard deviation to raw-series standard deviation is **0.418**, showing that a non-negligible amount of short-term variation remains. These statistics provide descriptive motivation for the four-channel temporal representation; whether the additional channels improve forecasting performance is evaluated separately through the input-matched experiments.

Table 1. Temporal dependence and causal decomposition statistics of daily tile-access series across five cities

| Cities | Lag-1 Pearson r | Lag 7 Pearson r | Raw—trend r | Residual SD ratio |
| --- | --- | --- | --- | --- |
| Rome | 0.588 [0.549, 0.635] | 0.783 [0.652, 0.846] | 0.585 [0.549, 0.638] | 0.414 [0.367, 0.505] |
| Milan | 0.518 [0.507, 0.539] | 0.840 [0.812, 0.857] | 0.515 [0.502, 0.534] | 0.387 [0.355, 0.432] |
| Vienna | 0.528 [0.525, 0.551] | 0.786 [0.759, 0.809] | 0.523 [0.519, 0.556] | 0.384 [0.362, 0.406] |
| San Francisco | 0.465 [0.378, 0.525] | 0.593 [0.511, 0.678] | 0.460 [0.340, 0.595] | 0.557 [0.461, 0.628] |
| Seoul | 0.711 [0.647, 0.748] | 0.697 [0.688, 0.729] | 0.745 [0.681, 0.785] | 0.475 [0.446, 0.485] |
| **Overall median** | **0.543 [0.518, 0.623]** | **0.770 [0.688, 0.829]** | **0.554 [0.519, 0.657]** | **0.418 [0.363, 0.485]** |

Cross-level correspondence was examined using the known parent–child indices. For each adjacent pair of zoom levels, the access volumes of each $2 \times 2$ child-tile group at level $z + 1$ were averaged and mapped to the corresponding parent tile at level $z$. Spearman rank correlation was then calculated between parent-level access volumes and the aggregated child-level values for each city and each day. The analysis was performed directly on the original access volumes, without logarithmic transformation or spatial smoothing. Figure 5.1.2 reports the median correlation over the 329 observation days together with 95% confidence intervals estimated using a 7-day moving-block bootstrap.

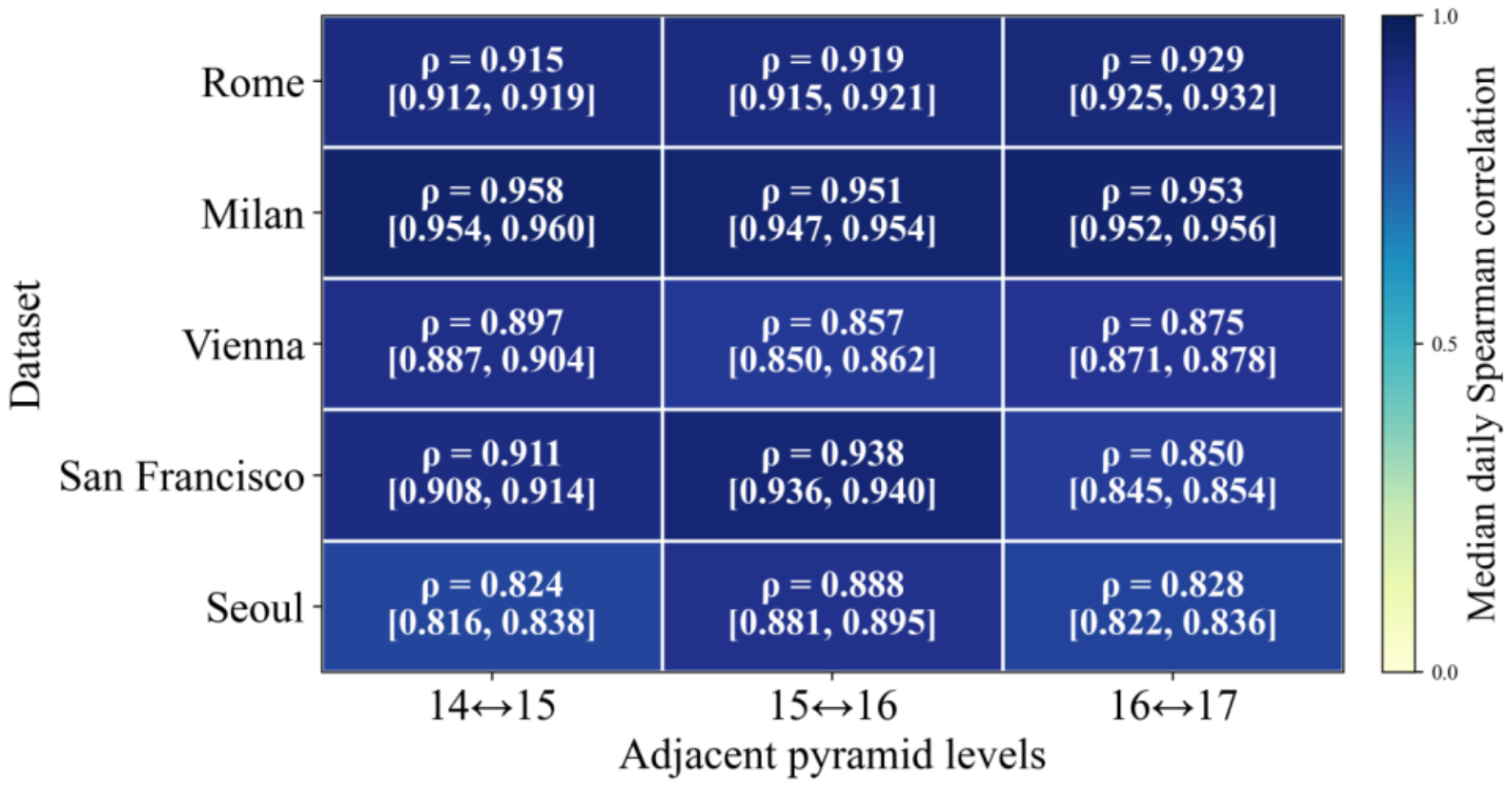

Figure 4. Daily spatial rank correlations between adjacent OSM zoom levels across five cities.

Across the 15 city–adjacent-level combinations, the median daily Spearman correlations range from **0.824 to 0.958**, and the correlations are positive for all 329 observation days in every combination. These results indicate a strong and persistent similarity in spatial ranking between adjacent zoom levels while also confirming that activity at different levels is not a direct numerical replication of the same signal. The analysis therefore supports the use of parent–child correspondence for cross-scale feature exchange, but does not imply conservation of access volume, causal dependence, or a predetermined direction of information flow. The forecasting value of explicit pyramid fusion is evaluated separately through the ablation experiments.

Overall, the dataset exhibits temporal dependence, within-level spatial structure, and strong cross-level spatial correspondence. These characteristics provide the empirical motivation for the three principal components of MP-STGNet: causal temporal representation, Moran-guided spatial modelling, and pyramid-based cross-scale fusion.

### 5.1.2 Baseline Methods

To evaluate MP-STGNet against different spatio-temporal modelling paradigms, six representative forecasting models were selected as baselines. They cover spatial–temporal attention, adaptive graph learning, hierarchical dependency modelling, mixture-of-experts architectures, and long-range Transformer-based modelling.

**ASTGCN** (Guo et al., 2019) uses spatial and temporal attention mechanisms to model dynamic relationships between nodes and the varying importance of historical time steps. It represents an attention-based graph convolutional approach to spatio-temporal forecasting.

**Graph WaveNet (GWN)** (Wu et al., 2019) combines dilated causal convolution, graph convolution, and adaptive adjacency learning. In addition to predefined spatial structure, it learns latent node relationships directly from the data and provides a strong graph-based forecasting baseline closely related to the temporal backbone used in MP-STGNet.

**HSDGNN** (Zhou et al., 2025) learns hierarchical spatio-temporal dependencies for multivariate time-series forecasting. It is included to compare a general learned hierarchical representation with the geographically deterministic hierarchy used by MP-STGNet. Importantly, the hierarchy learned by HSDGNN does not correspond directly to the fixed spatial containment relationships of the OSM tile pyramid.

**AdpSTGCN** (Zhang et al., 2024) learns adaptive graph structures from the observed data and combines them with spatio-temporal convolution, providing a comparison with methods that rely less heavily on predefined spatial adjacency.

**TESTAM** (Lee and Ko, 2024) employs a mixture-of-experts architecture with separate components for temporal, static-spatial, and dynamic-spatial patterns. An adaptive routing mechanism determines the contribution of each expert according to the input state.

**PDFormer** (Jiang et al., 2023) uses dynamic spatial attention to capture local and long-range dependencies and incorporates propagation delay to model asynchronous spatial evolution. It therefore provides a comparison with a Transformer-based approach designed for dynamic long-range spatio-temporal relationships.

All models were trained and evaluated using the same city-specific datasets, temporal splits, 28-day historical input window, 7-day forecasting horizon, and evaluation metrics. Each model predicts the same set of tile nodes across zoom levels 14–17. Methods requiring predefined graph structure use the same underlying spatial relationships where applicable, whereas models with adaptive graph learning or attention retain their original relationship-learning mechanisms. Moran guidance and explicit parent–child pyramid fusion are not added to the baseline models, thereby preserving their original modelling assumptions.

Optimisation settings, including the optimiser, learning rate, batch size, maximum number of training epochs, and early-stopping configuration, were selected according to the architecture and published implementation of each model. Model selection was based exclusively on validation performance; the test set was not used for hyperparameter tuning or checkpoint selection. The experimental design therefore standardises the data split, forecasting target, and evaluation protocol, rather than imposing identical optimisation hyperparameters on structurally different models.

Because MP-STGNet uses four temporal input channels whereas the standard GWN baseline uses only raw access volume, an additional input-matched experiment is conducted later to separate the effect of richer temporal inputs from that of the proposed architecture. Together with the No-Moran and No-Pyramid ablations, this experiment evaluates the incremental contributions of the temporal representation, Moran guidance, and pyramid fusion independently.

### 5.1.3 Experimental Settings and Evaluation Metrics

For each city, the 329 daily observations were divided chronologically into **197 training days**, **66 validation days**, and **66 test days**. Input–output windows were constructed entirely within their respective partitions to prevent observations from crossing partition boundaries. With 28 historical days used to predict the following 7 days, the training, validation, and test partitions contain 163, 32, and 32 forecasting windows, respectively. The validation set was used for hyperparameter selection, early stopping, and checkpoint selection, whereas the test set was reserved exclusively for final evaluation.

This protocol constitutes a fixed temporal holdout. Because adjacent forecasting windows share some target dates, the 32 test windows are not treated as statistically independent replicates. This distinction is taken into account in the subsequent statistical analyses.

Tile-access values at **zoom levels 14–17** were standardised separately for each city and zoom level. The mean and standard deviation used for standardisation were calculated exclusively from the corresponding training partition and then applied unchanged to the validation and test sets. For MP-STGNet, the trend, periodic, and residual components were also constructed causally, using only the current and preceding observations. Predictions were transformed back to the original access-volume scale before evaluation.

Forecasting performance was evaluated using mean absolute error (**MAE**), root mean squared error (**RMSE**), and the Pearson correlation coefficient (**COR**). MAE measures the average magnitude of absolute prediction errors, while RMSE assigns greater weight to larger deviations. Lower values indicate better performance for both metrics. COR measures the overall linear agreement between predicted and observed access volumes, with higher values indicating stronger correspondence in their spatio-temporal variation. When evaluated jointly across tiles, dates, and forecasting horizons, COR reflects overall spatio-temporal agreement.

MAPE is not used as a primary metric because the dataset contains zero and near-zero tile-access values, for which percentage errors may be undefined or disproportionately large.

For the overall city-level evaluation, predictions from all four zoom levels, all test windows, and all seven forecasting steps are flattened and evaluated jointly on the original access-volume scale. The resulting metrics therefore constitute a micro-averaged evaluation weighted by the number of predicted observations, meaning that finer zoom levels containing more tile nodes contribute more strongly to the overall result. To ensure that this aggregation does not obscure performance at individual spatial resolutions, results are also reported separately for zoom levels 14–17.

Performance is additionally evaluated at each of the seven forecasting horizons to examine how prediction accuracy changes with increasing lead time. The overall RMSE and COR reported in the main comparison are computed from all predictions across the seven horizons jointly; they are not obtained by averaging the seven horizon-specific RMSE or COR values. All metrics are calculated independently for each city, and observations from different cities are never pooled into a single evaluation sample.

This setup provides a common forecasting protocol for comparing MP-STGNet with the baseline models while retaining separate analyses of city-level, zoom-level, and forecasting-horizon behaviour.

## 5.2 Experimental Results and Performance Analysis

### 5.2.1 Overall Cross-City Performance and Multi-Step Forecasting

Table 2 reports the overall forecasting performance of MP-STGNet and the six baseline models across the five cities. The results are based on multiple independent runs and are reported as mean ± standard deviation. This comparison examines whether the proposed model maintains its performance across cities with substantially different spatial extents, numbers of tile nodes, and access patterns.

Table 2. Overall forecasting performance of MP-STGNet and baseline models across five cities. Results are reported as mean ± standard deviation over multiple independent runs. Lower MAE and RMSE indicate better performance, whereas higher COR is better.

| City | Model | MAE | RMSE | COR |
| --- | --- | --- | --- | --- |
| Rome | MP-STGNet | **87.7822 ± 1.3416** | **243.3111 ± 1.3637** | **0.9647 ± 0.0004** |
| | GWN | 88.8870 ± 0.7564 | 249.6178 ± 0.2866 | 0.9633 ± 0.0001 |
| | ASTGCN | 108.3372 ± 8.1761 | 291.3438 ± 21.0885 | 0.9565 ± 0.0046 |
| | HSDGNN | 110.7651 ± 5.2582 | 285.7258 ± 8.6279 | 0.9573 ± 0.0029 |
| | AdpSTGCN | 122.6684 ± 3.5915 | 363.6274 ± 27.6124 | 0.9309 ± 0.0102 |
| | TESTAM | 103.9606 ± 12.6964 | 308.6968 ± 25.9712 | 0.9561 ± 0.0034 |
| | PDFormer | 91.0097 ± 0.5426 | 266.0385 ± 3.2205 | 0.9584 ± 0.0008 |
| Milan | MP-STGNet | **44.3462 ± 0.1367** | **189.2430 ± 1.4922** | **0.9681 ± 0.0001** |
| | GWN | 46.1383 ± 1.2006 | 199.7133 ± 3.5023 | 0.9667 ± 0.0002 |
| | ASTGCN | 51.0720 ± 0.9051 | 206.4451 ± 1.9797 | 0.9640 ± 0.0004 |
| | HSDGNN | 50.1366 ± 0.9699 | 207.9896 ± 2.1759 | 0.9650 ± 0.0009 |
| | AdpSTGCN | 59.1632 ± 3.5856 | 224.2460 ± 7.7346 | 0.9621 ± 0.0014 |
| | TESTAM | 58.2148 ± 1.9470 | 242.5303 ± 15.2744 | 0.9617 ± 0.0029 |
| | PDFormer | 47.7764 ± 0.4836 | 206.6578 ± 2.0768 | 0.9662 ± 0.0002 |
| Vienna | MP-STGNet | **26.7098 ± 0.1690** | **81.8849 ± 0.0938** | **0.9778 ± 0.0001** |
| | GWN | 30.0096 ± 1.2698 | 92.2053 ± 1.8281 | 0.9766 ± 0.0005 |
| | ASTGCN | 30.9446 ± 0.8665 | 94.8408 ± 2.3500 | 0.9736 ± 0.0011 |
| | HSDGNN | 31.0039 ± 0.6441 | 93.1012 ± 0.8095 | 0.9741 ± 0.0006 |
| | AdpSTGCN | 32.4826 ± 1.2979 | 96.3258 ± 2.9583 | 0.9707 ± 0.0021 |

| City | Model | MAE | RMSE | COR |
|---|---|---|---|---|
| | TESTAM | 32.8458 ± 3.3844 | 99.7591 ± 4.5841 | 0.9708 ± 0.0029 |
| | PDFormer | <u>29.1033 ± 0.1193</u> | 92.2433 ± 0.4309 | 0.9741 ± 0.0002 |
| San Francisco | MP-STGNet | **21.0193 ± 0.5467** | **252.7063 ± 9.0265** | <u>0.9052 ± 0.0021</u> |
| | GWN | <u>25.0145 ± 0.2880</u> | 304.9554 ± 4.1224 | 0.8886 ± 0.0027 |
| | ASTGCN | 26.2883 ± 0.8397 | <u>265.9786 ± 4.2295</u> | **0.9132 ± 0.0036** |
| | HSDGNN | 27.5103 ± 1.2783 | 295.7587 ± 6.9259 | 0.8811 ± 0.0050 |
| | AdpSTGCN | 34.2454 ± 1.6057 | 384.6663 ± 57.2869 | 0.8458 ± 0.0204 |
| | TESTAM | 26.4450 ± 1.9776 | 340.4631 ± 20.9156 | 0.8679 ± 0.0211 |
| | PDFormer | 26.8104 ± 2.3156 | 323.4578 ± 21.8975 | 0.8884 ± 0.0074 |
| Seoul | MP-STGNet | 38.6304 ± 0.3607 | **130.5533 ± 0.5855** | **0.9378 ± 0.0017** |
| | GWN | 46.6568 ± 3.6399 | 145.9626 ± 4.6026 | <u>0.9333 ± 0.0012</u> |
| | ASTGCN | <u>35.9895 ± 0.0117</u> | 146.0483 ± 3.5950 | 0.9150 ± 0.0060 |
| | HSDGNN | **34.0815 ± 0.5683** | <u>133.2572 ± 3.6423</u> | 0.9305 ± 0.0058 |
| | AdpSTGCN | 49.5871 ± 3.3673 | 173.2968 ± 8.6861 | 0.8961 ± 0.0163 |
| | TESTAM | 46.1852 ± 6.6587 | 155.2551 ± 3.8465 | 0.9162 ± 0.0119 |
| | PDFormer | 64.9134 ± 8.3860 | 209.8465 ± 13.2663 | 0.8046 ± 0.0226 |

The most consistent advantage of MP-STGNet is its control of prediction-error magnitude. It achieves the lowest RMSE in all five cities and the lowest MAE in Rome, Milan, Vienna, and San Francisco. Relative to the strongest baseline for each city and metric, MP-STGNet reduces MAE and RMSE by an average of **3.20%** and **5.20%**, respectively. The improvements are particularly pronounced in San Francisco, where MAE decreases by **15.97%**, and in Vienna, where MAE and RMSE decrease by **8.22%** and **11.19%**, respectively. These results indicate that the performance gains are not confined to a single city or error metric.

Lower prediction errors are generally accompanied by stronger overall agreement between predictions and observations. MP-STGNet achieves the highest COR in Rome, Milan, Vienna, and Seoul. San Francisco is the only exception: its COR of 0.9052 is lower than the 0.9132 achieved by ASTGCN, although MP-STGNet still reduces MAE and RMSE by 15.97% and 4.99%, respectively, relative to the strongest corresponding baselines. This suggests that the improvement in San Francisco is primarily associated with more accurate estimation of access-volume magnitude rather than uniformly superior reconstruction of the overall correlation structure.

Seoul provides another important qualification. HSDGNN achieves the lowest MAE, whereas MP-STGNet achieves the lowest RMSE and the highest COR. Thus, MP-STGNet is more effective at limiting relatively large prediction errors and preserving the overall spatio-temporal variation, but it does not minimise the average absolute deviation in this city. The results therefore do not support a claim of uniform superiority across all metrics; instead, the benefit of the proposed spatial modelling depends partly on the characteristics of urban activity and the evaluation criterion.

To examine whether the observed advantages are restricted to short forecasting horizons, Figure 5 compares model performance over the seven prediction steps. In Rome, Milan, and Vienna, prediction errors generally increase with forecasting horizon, but MP-STGNet maintains comparatively low MAE and RMSE over most steps. San Francisco exhibits greater variation at intermediate horizons, yet the error increase of MP-STGNet remains relatively restrained. Seoul again shows the same trade-off observed in the overall evaluation: some baselines achieve lower MAE at particular horizons, whereas MP-STGNet remains stronger in RMSE and COR.

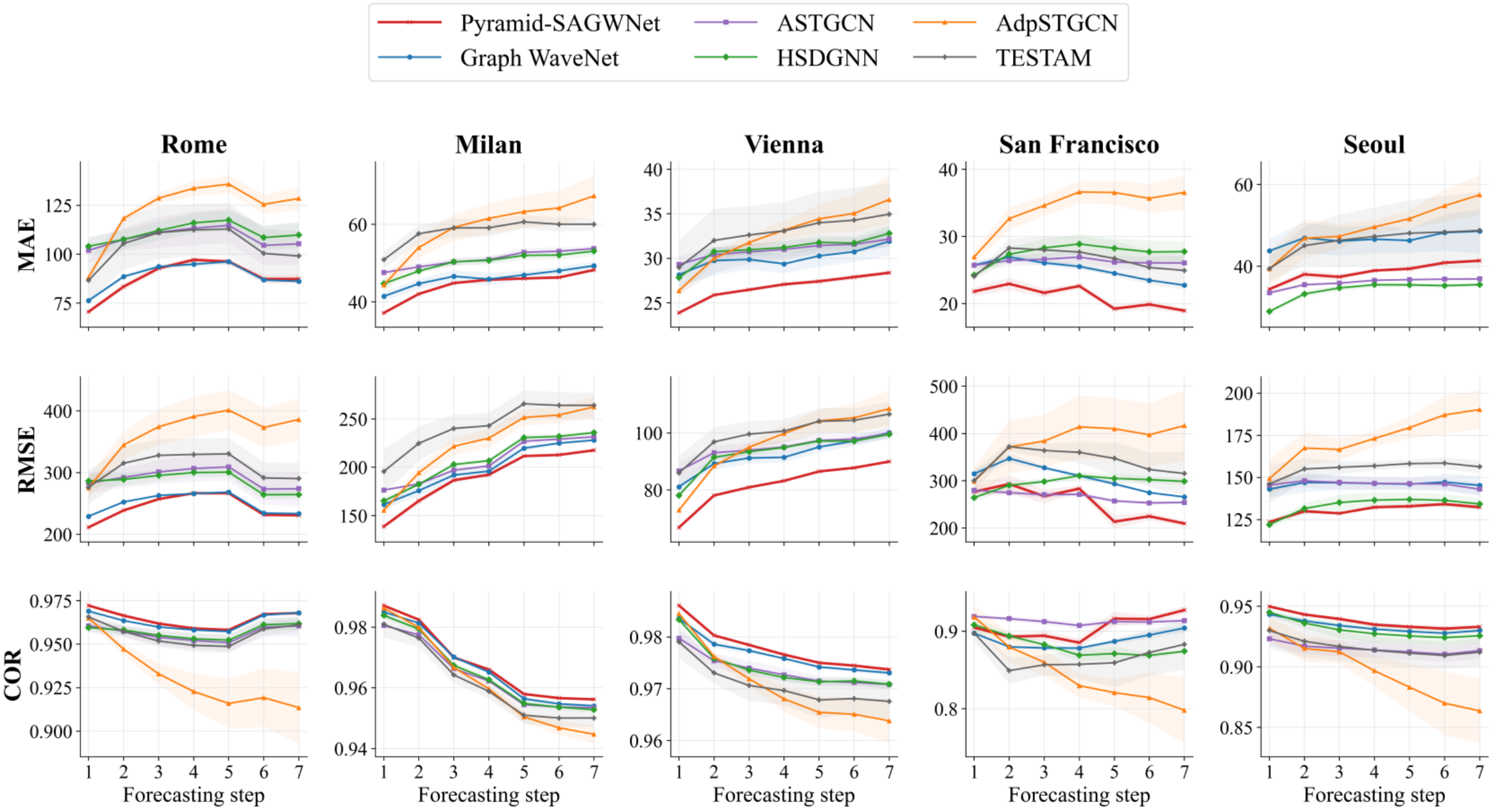

Figure 5. Forecasting performance of MP-STGNet and baseline models across seven prediction horizons in five cities.

Overall, the horizon-specific results indicate that the advantage of MP-STGNet is not attributable solely to the first few prediction steps. Its error-control capability generally persists as the forecasting horizon increases, although the magnitude of the advantage remains city- and metric-dependent.

### 5.2.2 Performance across zoom levels

The overall metrics in Table 2 combine predictions from all four zoom levels. Because the number of tiles increases substantially with spatial resolution, such micro-averaged results may be influenced more strongly by finer zoom levels. We therefore further examine forecasting performance separately at zoom levels 14–17.

Figure 6 presents the seven-step MAE for each city and zoom level. In Rome, Milan, Vienna, and San Francisco, MP-STGNet generally lies near the lower boundary of the model-error curves across most zoom levels and forecasting horizons. This pattern indicates that the overall advantage is not driven by a single prediction day or a single spatial resolution.

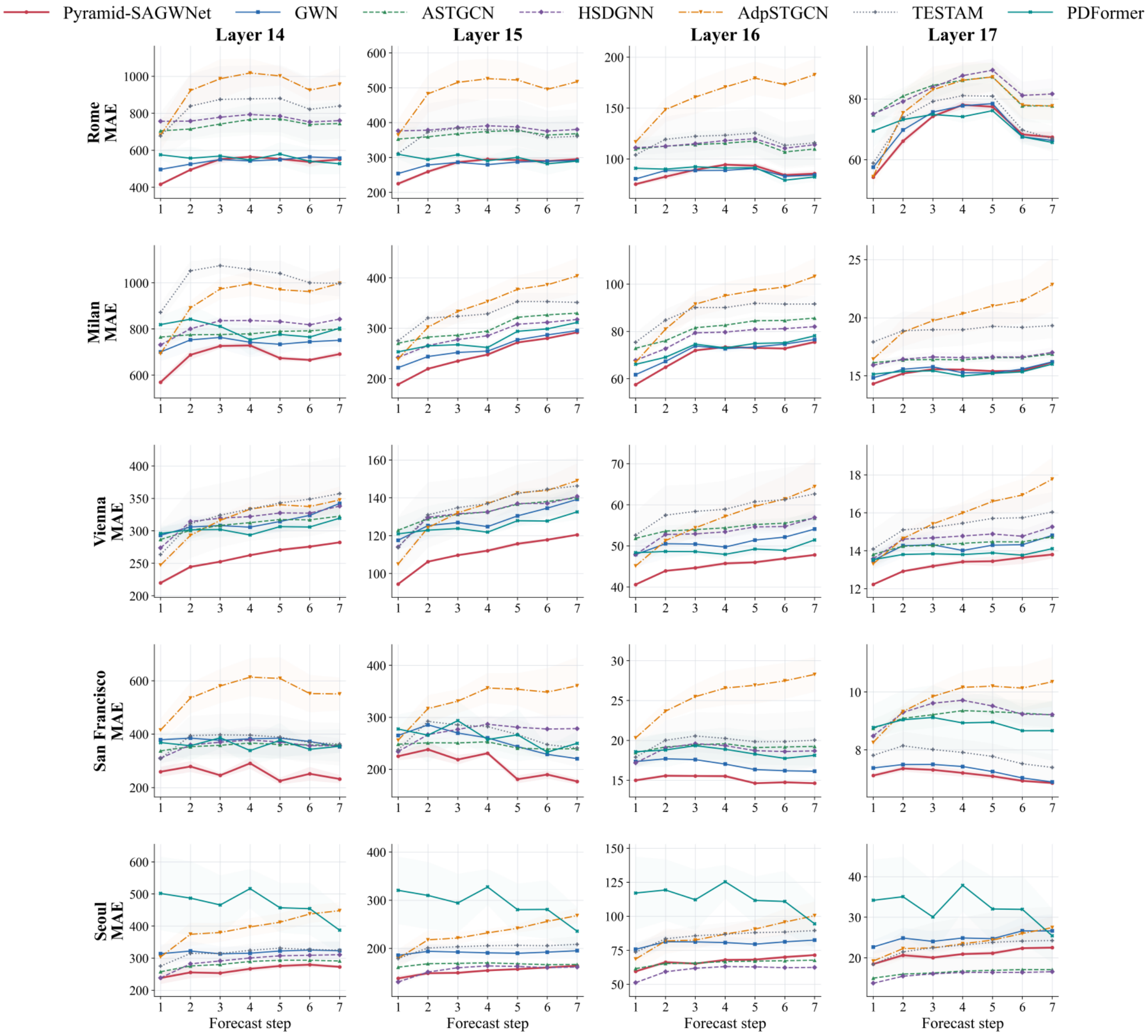

Figure 6. Seven-step MAE of MP-STGNet and baseline models across zoom levels 14–17 in five cities. Rows correspond to cities and columns to zoom levels, showing how forecasting error changes with prediction horizon and spatial resolution

Differences between models are more pronounced at the coarser zoom levels, particularly levels 14 and 15. At these resolutions, each tile covers a relatively large geographic area and differences in the estimated magnitude of regional hotspots contribute strongly to model separation. As the spatial resolution increases, the performance curves become more closely grouped. Nevertheless, MP-STGNet generally retains relatively low MAE at the finer levels, indicating that its ability to control local prediction errors does not disappear as the tile grid becomes more detailed.

These level-specific results also show that the overall gains are not simply produced by the larger number of nodes at the finer zoom levels. Improvements are observed across multiple resolutions, with particularly clear differences at the coarser levels. This is consistent with the intended role of cross-scale modelling, in which coarse-level regional information and finer-scale local structure provide complementary predictive context.

Seoul again represents an important exception. HSDGNN or ASTGCN achieves lower MAE at some finer zoom levels, while MP-STGNet exhibits stronger RMSE performance at zoom levels 14–16. Taken together with the city-level results, this suggests that the principal strength of MP-STGNet lies in the stable suppression of relatively large deviations. Its advantage in average absolute error is less consistent when activity is highly localised at fine spatial resolutions.

### 5.2.3 Time-series prediction analysis

Aggregate error metrics indicate overall forecasting accuracy but provide limited insight into how predictions follow the temporal evolution of activity. To complement the quantitative comparison, Figure 7 presents the observed and predicted tile-access series for Milan over the full test period, comparing MP-STGNet with the strongest baseline at zoom levels 14–17.

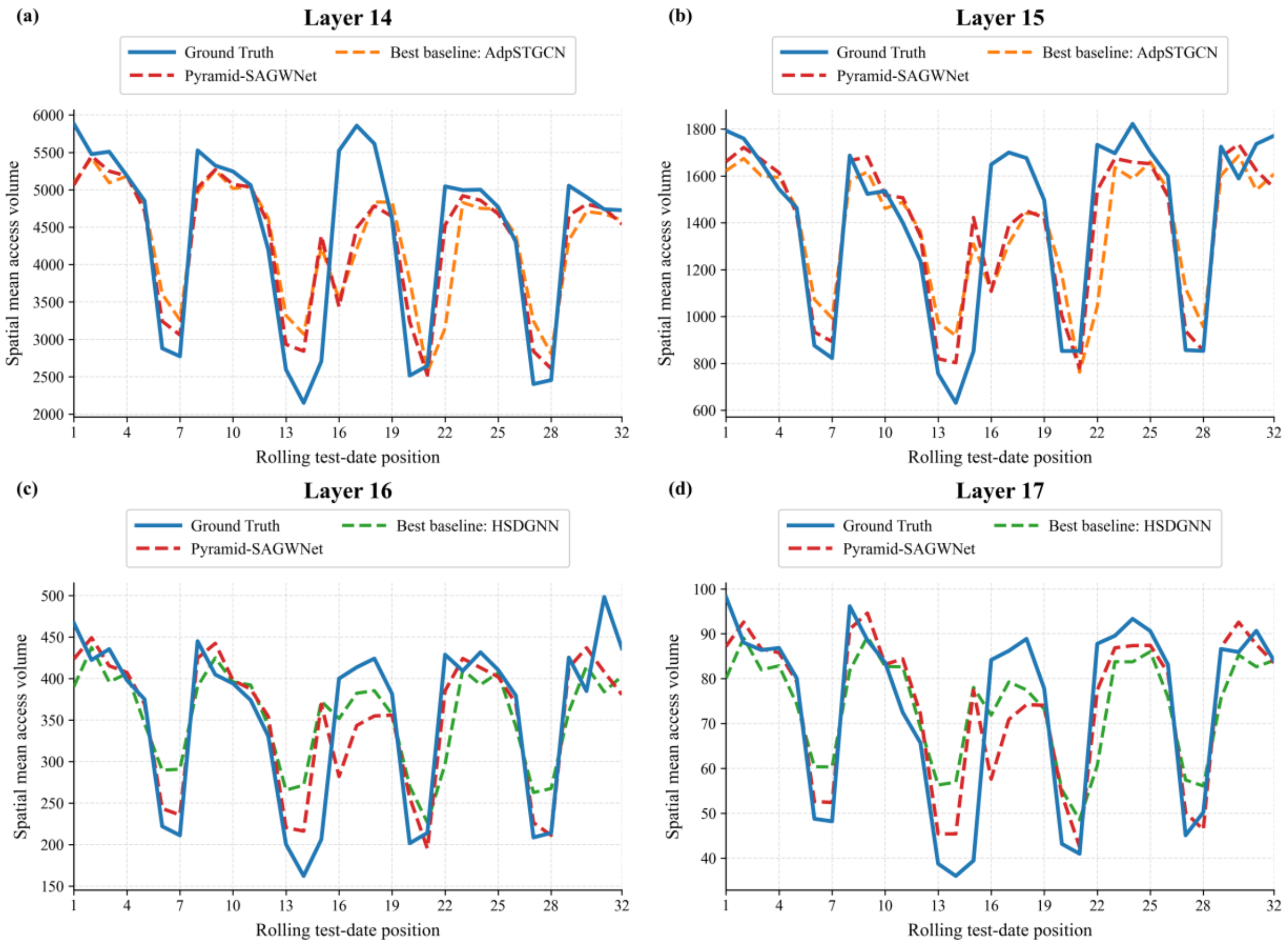

Figure 7. Observed and predicted tile-access volumes for Milan across zoom levels 14–17 over the test period. Predictions from MP-STGNet are compared with those of the strongest baseline at each level to illustrate temporal tracking across different spatial resolutions.

Across the four zoom levels, MP-STGNet achieves sequence-level RMSE values of **636.32, 183.88, 50.42, and 10.53** for zoom levels 14–17, respectively, all lower than those of the corresponding strongest baselines. The predicted series also follow the observed trajectories more closely during recurring declines, low-activity periods, and subsequent recoveries.

The Milan example illustrates that the improvement extends across substantially different access-volume scales. At coarse zoom levels, where absolute request volumes are relatively large, MP-STGNet better captures broad temporal changes while reducing large deviations. At finer levels, where access volumes are smaller and local variation becomes more prominent, the model continues to reproduce the principal temporal pattern with lower overall error. This qualitative evidence is consistent with the level-specific quantitative results and suggests that the model can retain the main temporal dynamics while reducing forecasting error across multiple spatial resolutions.

## 5.3 Ablation analysis

This section examines whether the two proposed spatial components, i.e., Moran-guided spatial modelling and pyramid cross-scale fusion, provide distinguishable contributions to the complete MP-STGNet architecture. Against the full model, three ablation configurations are constructed under the same data splits, input–output windows, optimisation settings, and evaluation protocol: No-Moran, No-Pyramid, and No-Both (both components are removed).

### 5.3.1 Overall and Horizon-Specific Ablation Effects

Table 3 reports the relative change in RMSE after removing each component. Positive values indicate that the ablated model produces higher error than the full model.

Table 3. Relative change in RMSE after removing the Moran-guided and pyramid-fusion components across five cities. Values are expressed as percentages relative to the full model; positive values indicate increased RMSE after ablation.

| Configuration | Rome | Milan | Vienna | San Francisco | Seoul |
| --- | --- | --- | --- | --- | --- |
| No-Moran | +3.35 | +1.30 | +0.42 | +0.88 | +4.26 |
| No-Pyramid | +0.00 | +0.08 | +0.23 | +1.15 | +1.74 |
| No-Both | +1.64 | +1.91 | +0.59 | -0.25 | +2.57 |

The results show that Moran guidance provides more consistent cross-city contribution. Removing the Moran component increases RMSE in all five cities, by 3.35% in Rome, 1.30% in Milan, 0.42% in Vienna, 0.88% in San Francisco, and 4.26% in Seoul, corresponding to an average increase of 2.04%. By contrast, removing pyramid fusion produces a smaller average RMSE increase of 0.64%. The effect is strongest in Seoul and San Francisco, where RMSE increases by 1.74% and 1.15%, respectively.

Removing both modules simultaneously increases the five-city average MAE and RMSE by **2.40% and 1.29%**, respectively. These results suggest that Moran guidance provides the more stable independent benefit under the current evaluation setting, whereas the contribution of explicit pyramid fusion is smaller and more dependent on the characteristics of individual cities. At the same time, the deterioration observed after removing both components indicates that the complete architecture cannot generally be replaced by either spatial mechanism alone.

### 5.3.2 Layer-Specific Joint Effects

To examine whether the combined effect of Moran guidance and pyramid fusion differs across spatial resolutions, Table 4 reports the RMSE improvement of the full model relative to No-Both separately for zoom levels 14–17. It also provides a descriptive interaction measure at the city level.

The joint improvement is defined as

$$\Delta_{\text{joint}} = \frac{\text{RMSE}_{\text{No-Both}} - \text{RMSE}_{\text{Full}}}{\text{RMSE}_{\text{No-Both}}} \times 100\%. \tag{20}$$

The descriptive interaction effect is defined as $\Delta_{\text{int}} = \Delta_{\text{joint}} - \Delta_{\text{Moran}} - \Delta_{\text{Pyramid}}$, where $\Delta_{\text{Moran}}$ and $\Delta_{\text{Pyramid}}$ denote the corresponding single-component improvements. A positive interaction value indicates that the joint improvement exceeds the simple sum of the two individual effects, whereas a negative value indicates overlap or partial cancellation between them.

Table 4. Layer-specific joint RMSE improvement of the full model over No-Both and descriptive interaction effects of Moran guidance and pyramid fusion. Positive joint improvement values indicate lower RMSE for the full model. City-level values are calculated from aggregated city RMSE; interaction effects are descriptive only.

| City | Layer14 | Layer15 | Layer16 | Layer17 | Overall | Interactive effect |
| --- | --- | --- | --- | --- | --- | --- |
| **Rome** | +2.58 | +0.96 | +0.62 | +0.93 | +1.61 | +1.68 |
| **Milan** | +2.70 | +0.56 | +1.11 | +0.30 | +1.87 | −0.52 |
| **Vienna** | +1.26 | −0.23 | −0.11 | −0.34 | +0.58 | +0.06 |
| **San Francisco** | +3.39 | −1.71 | +2.35 | +0.62 | −0.25 | +2.29 |
| **Seoul** | +0.74 | +3.27 | +5.01 | +2.43 | +2.51 | +3.34 |

Across the 20 city–zoom-level combinations, 16 show positive joint RMSE improvement, indicating that the complete model outperforms No-Both at most spatial resolutions. The largest improvements include 5.01% for Seoul at zoom level 16, 3.27% for Seoul at zoom level 15, 3.39% for San Francisco at zoom level 14, and 2.35% for San Francisco at zoom level 16. These results show that the combined spatial mechanisms can contribute across both coarse and relatively fine resolutions.

However, the benefit is not uniform across all zoom levels. Negative joint improvements occur at Vienna zoom levels 15–17 and at San Francisco zoom level 15. In particular, the −1.71% result for San Francisco at zoom level 15, combined with the relatively large error magnitude at this level, leads to a city-level joint improvement of −0.25%. The layer-specific results therefore support the usefulness of the complete spatial architecture across most city–level combinations, but do not support a claim of consistent improvement at every spatial resolution.

The city-level interaction effects show further heterogeneity. Positive effects are observed in Rome (1.68%), San Francisco (2.29%), and Seoul (3.34%), whereas Milan shows a negative interaction of −0.52% and Vienna is close to zero at 0.06%. These differences suggest that the extent to which Moran guidance and pyramid fusion provide complementary information varies substantially between cities.

The results also show that a positive joint improvement does not necessarily imply positive interaction between the two components. For example, at Seoul zoom level 17, the descriptive interaction is negative, while the full model still improves RMSE over No-Both by 2.43%. In such cases, the joint gain may be driven mainly by one strong component while the other introduces partially redundant information.

Taken together, the ablation results indicate that Moran-guided spatial modelling is the more consistently beneficial component, whereas the contribution of explicit pyramid fusion is more sensitive to city and zoom level. The heterogeneous interaction patterns further suggest that the optimal strength of spatial prior injection may vary across geographic contexts and resolutions, motivating future extensions based on city- or level-adaptive gating.

## 5.4 Mechanism Analysis

### 5.4.1 Effects of Moran Feature Injection

The ablation results in Section 5.3 show that Moran guidance provides the most consistent contribution among the proposed spatial components. In this section, we further examine whether the Moran prior is supported by the observed spatial structure of tile activity and how its inclusion affects forecasting performance.

We first analyse spatial autocorrelation over seven consecutive days in Milan. Across the four zoom levels, the global Moran’s I values range from 0.821 to 0.914, remaining at or above 0.909 from the third to the fifth day before decreasing to 0.821 on the seventh day. Among the top 25% highest-access tiles at each zoom level, the proportion with positive local Moran’s I ranges from 98.2% to 100.0% across the seven days. These results indicate persistent positive spatial autocorrelation: most high-access tiles are embedded within similarly high-access neighbourhoods. This provides empirical support for using Moran statistics as spatial-state information, although the descriptive analysis alone does not establish their forecasting benefit.

To evaluate the predictive contribution of Moran guidance more directly, Figure 8 compares the full model with the No-Moran configuration across the seven forecasting horizons in Rome.

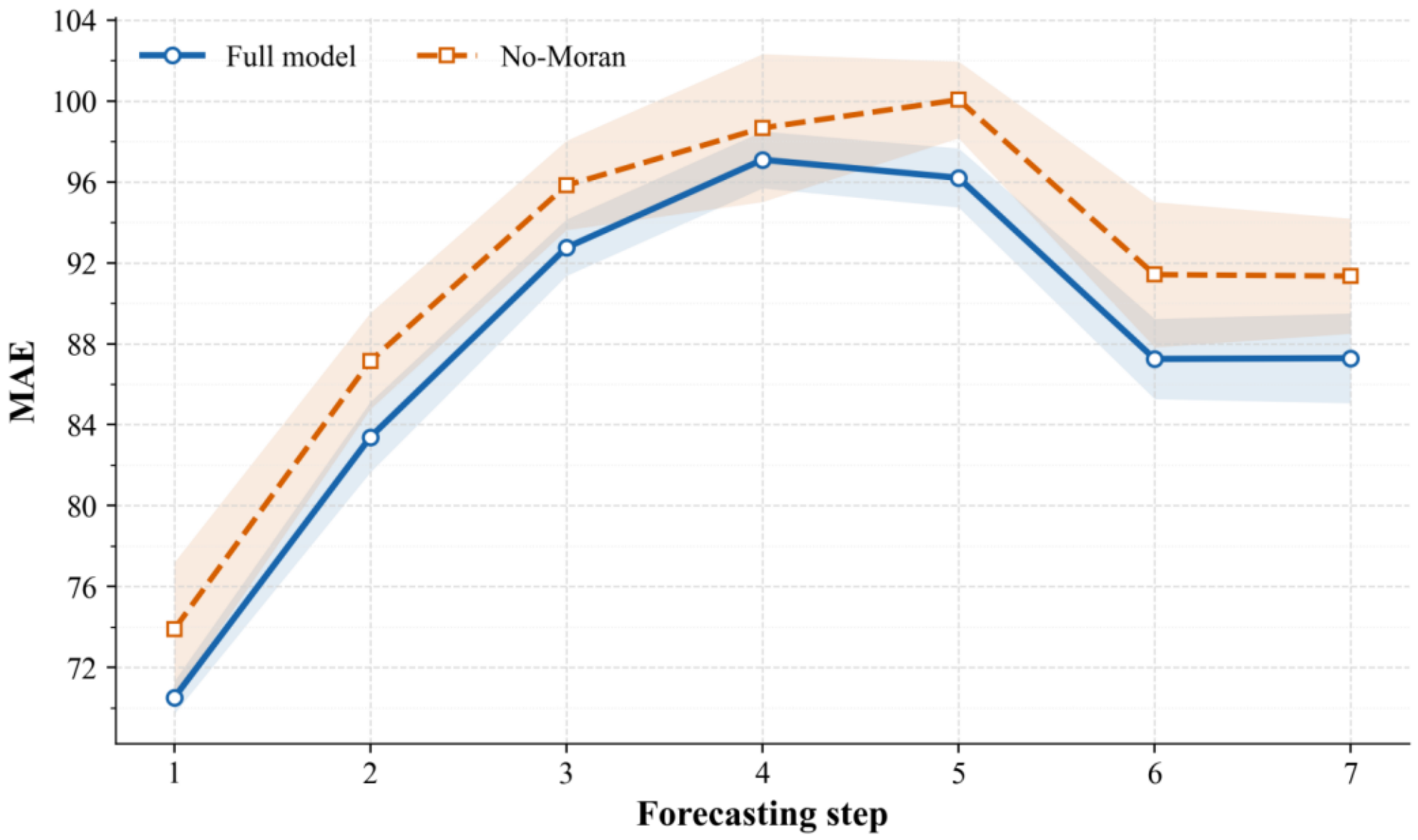

Figure 8. Seven-step MAE comparison between the full MP-STGNet and the No-Moran variant in Rome. Lower values indicate better forecasting performance.

No-Moran produces higher MAE than the full model at every prediction horizon. Across all test windows, removing Moran guidance increases MAE by 4.67%, with a 95% confidence interval of 1.80%–8.73% and an adjusted $q$ value of 0.008. The direction of the effect is also consistent across the three independent training seeds. In addition, the corresponding RMSE improves by 0.98%, although its confidence interval includes zero. Overall, these findings provide consistent evidence that Moran guidance enhances MAE performance in Rome across forecasting horizons and independent training runs, indicating its contribution to improving prediction accuracy.

Based on the above analyses, we argue that Moran guidance can be interpreted as a mechanism for **conditioning spatial modelling on the current neighbourhood autocorrelation state**. The Milan statistics demonstrate that the underlying spatial prior is present in the data, while the Rome ablation shows that this information can translate into measurable forecasting improvement under particular city and metric conditions. Its effect therefore remains context-dependent rather than universally uniform.

### 5.4.2 Moran-Guided Graph Propagation Analysis

MP-STGNet incorporates Moran-guided spatial information not only through node feature enhancement but also through the calibration of graph propagation. To investigate this mechanism, we examine how Moran guidance modifies the learned adaptive graph structure across zoom levels 14–17. Specifically, we compare the base adaptive support, $\boldsymbol{A}_{\text{base}}$, with the Moran-calibrated propagation support, $\boldsymbol{A}_{\text{final}}$, to identify changes in connection weights and their variation across spatial resolutions. Their difference, $\Delta\boldsymbol{A} = \boldsymbol{A}_{\text{base}} - \boldsymbol{A}_{\text{final}}$, is shown in Figure 9.

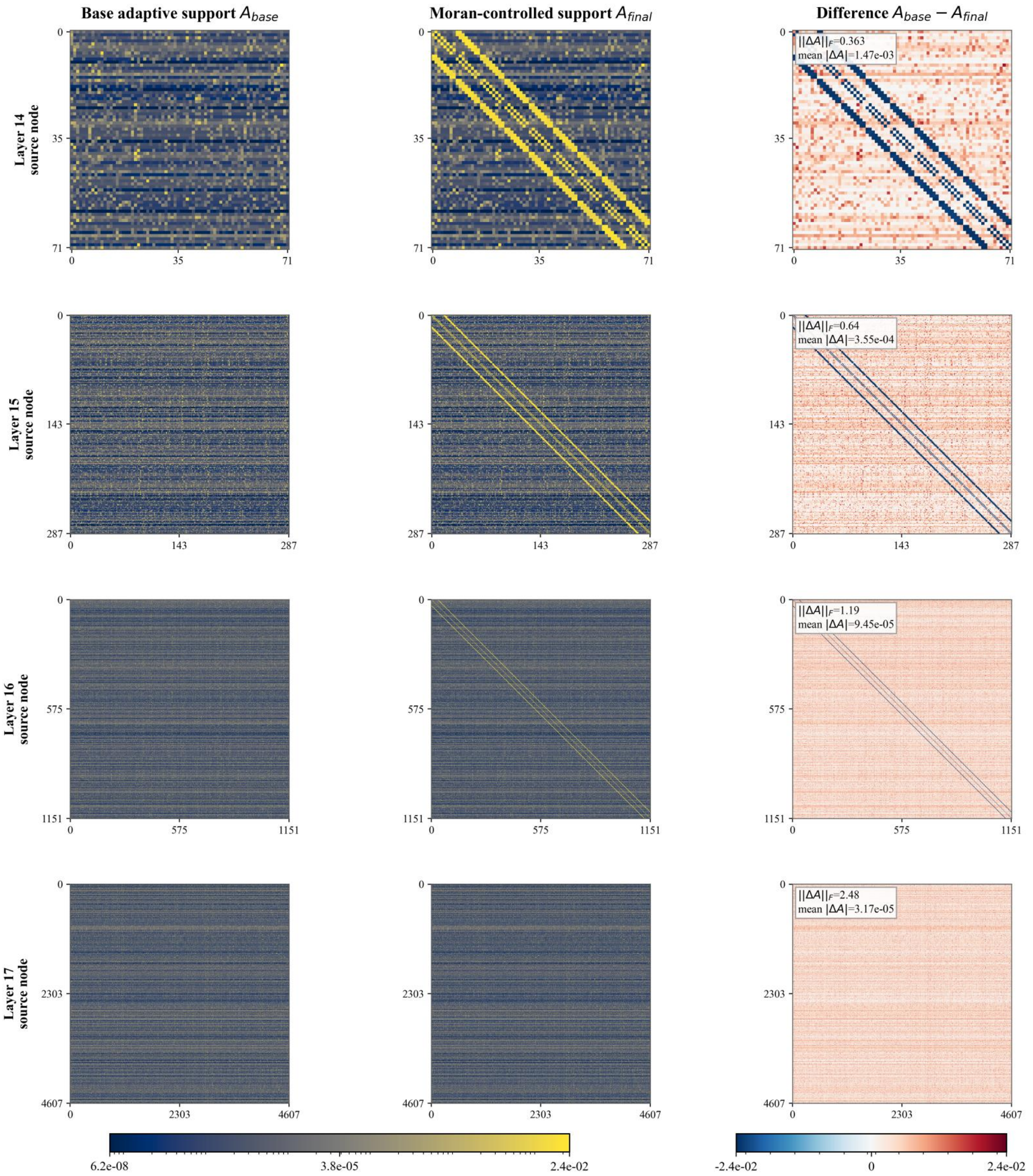

Figure 9. Base adaptive support $\boldsymbol{A}_{\text{base}}$, Moran-calibrated support $\boldsymbol{A}_{\text{final}}$, and their difference $\Delta \boldsymbol{A}$ across zoom levels 14–17 in Rome. $\boldsymbol{A}_{\text{base}}$ and $\boldsymbol{A}_{\text{final}}$ share the same logarithmic colour scale, whereas $\Delta \mathbf{A}$ uses a zero-centred diverging scale. Rows and columns denote source and target nodes, respectively.

Both support matrices are row-normalised, so the connection weights in each row sum to one. Consequently, positive values in $\Delta \boldsymbol{A}$ indicate connections whose relative weights are reduced after Moran calibration, whereas negative values indicate connections that receive greater weight. The difference matrix therefore reflects a **redistribution of propagation weights among candidate connections**, rather than a change in the total amount of propagated information.

The base adaptive support exhibits a dense long-tailed structure containing a small number of relatively strong connections and many weaker ones. After Moran calibration, stronger weights become more concentrated around the main diagonal and several approximately parallel bands, while other connections are correspondingly weakened. The same locations appear as negative values in $\Delta \boldsymbol{A}$, indicating an increase in their relative propagation weights. These patterns show that Moran guidance redistributes the connection weights of the learned adaptive graph according to the spatial-autocorrelation state of the current historical window.

The banded structure should not, however, be interpreted directly as geographic proximity. It reflects consistent offsets under the current node ordering, and no direct relationship between node-index distance and geographic distance has been established.

As the zoom level increases from 14 to 17, the number of nodes grows from 72 to 4,608. Over the same range, the Frobenius norm of $\Delta \boldsymbol{A}$ increases from 0.363 to 2.48, while its mean absolute element-wise difference decreases from $1.47 \times 10^{-3}$ to $3.17 \times 10^{-5}$. This indicates that Moran calibration continues to produce a detectable overall adjustment at finer resolutions, but that the adjustment is distributed across a much larger number of connections, reducing the average change per edge.

### 5.4.3 Spatial effect of pyramid fusion

The effect of pyramid fusion is further examined through the spatial distribution of prediction errors in Milan. Figure 10 compares the ground-truth tile activity with the signed errors of the full model and the No-Pyramid variant at the same forecasting time across zoom levels 14–17.

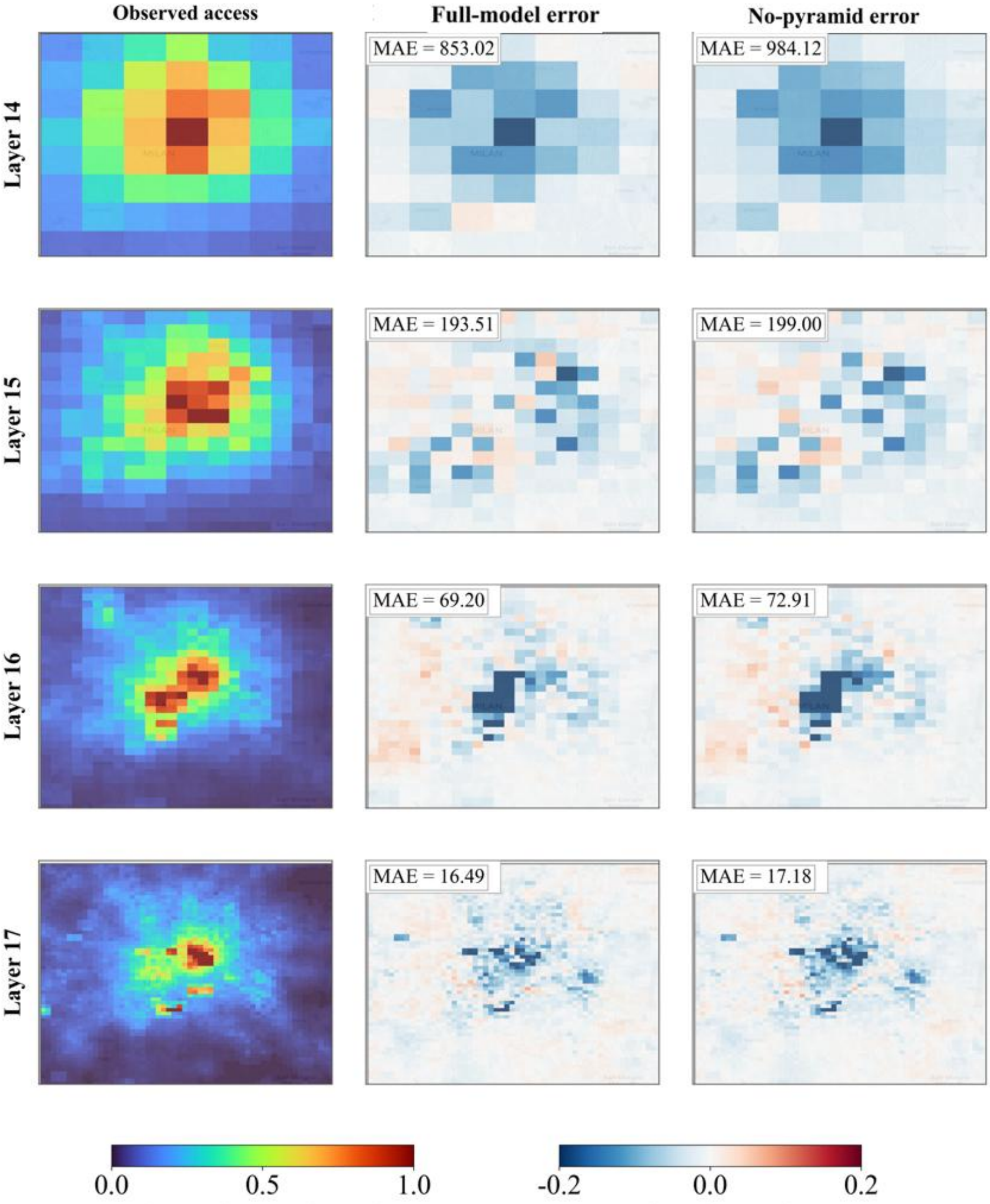

Figure 10. Ground-truth tile access volumes and signed prediction errors of the full MP-STGNet and No-Pyramid variant across zoom levels 14–17 in Milan. Signed error is defined as predicted minus observed access volume, with red indicating overestimation and blue indicating underestimation. Ground-truth values are linearly scaled to the 99.5th percentile within each zoom level, and the two error maps at each level use the same colour scale.

For this representative window, the full model reduces the underestimation around the central hotspot at zoom level 14 and decreases several localised high-magnitude error patches and scattered peripheral overestimations at zoom levels 15–17. The corresponding MAE values decrease across all zoom levels, representing reductions of 13.35%, 2.78%, 5.09%, and 3.99%, respectively.

This spatial pattern suggests that explicit parent–child information exchange is associated with simultaneous reductions in coarse-scale hotspot errors and finer-scale local deviations. It therefore provides an interpretable example of how pyramid fusion can use information shared across spatial resolutions.

However, the representative-window improvement should not be treated as evidence of a universally stable effect. In the corresponding No-Pyramid analyses, the paired MAE confidence intervals for four cities include zero, indicating that the independent contribution of pyramid fusion is not statistically stable across cities. Directional diagnostic experiments also suggest that different cities may favour bidirectional, top-down, or bottom-up information exchange.

Overall, the mechanism analyses indicate that Moran guidance and pyramid fusion operate on different forms of spatial structure. Moran calibration modifies information flow within a zoom level by redistributing graph propagation weights according to the current spatial-autocorrelation state, while pyramid fusion introduces an explicit pathway for information exchange between geographically corresponding parent and child tiles. Together, these visualisations provide complementary insights into how the two mechanisms shape graph propagation and spatial prediction errors, offering an interpretable explanation for the performance patterns observed in the multi-city evaluation and ablation experiments.

# 6 Discussion and conclusion

This study proposed MP-STGNet, integrating dynamic spatial autocorrelation and the native parent–child hierarchy of OSM tiles for multilevel virtual activity forecasting. Across five cities, MP-STGNet achieved the lowest RMSE in all cases and the lowest MAE in four, demonstrating consistent advantages in controlling large prediction errors. Input-matched experiments further showed that these improvements cannot be explained by additional temporal features alone, highlighting the contribution of the proposed architecture. The ablation and mechanism analyses provide further insight into the respective roles of Moran guidance and pyramid fusion.

Moran guidance exhibits more consistent contribution, with its removal increasing RMSE across all five cities. The mechanism analysis further demonstrates that Moran information enhances node representations and redistributes graph-propagation weights according to the observed spatial-autocorrelation state. These findings suggest that effective spatial modelling depends not only on which locations are connected, but also on how activity is organised across those locations. Incorporating dynamic spatial-autocorrelation information therefore provides a complementary means of capturing spatial dependencies beyond geographic adjacency and learned connectivity.

Pyramid fusion contributes through a different mechanism, explicitly exchanging information between geographically corresponding parent and child tiles while preserving their scale-specific activity patterns. Although its independent contribution is smaller and more heterogeneous, the ablation and spatial error analyses demonstrate benefits across multiple cities and spatial resolutions. The descriptive interaction results further suggest that Moran guidance and pyramid fusion can provide complementary or partially overlapping information, potentially because adaptive graph learning already captures some cross-level dependencies. These findings motivate further refinement of the existing gated fusion mechanism to better accommodate city- and scale-dependent spatial relationships.

Several limitations offer directions for future research. The evaluation covers five cities, 329 daily observations, and OSM zoom levels 14–17, with models trained separately for each city. Broader temporal and geographic evaluations are needed to investigate generalisation and cross-city transferability. Tile-access volume also remains a proxy for collective geographic information demand, potentially influenced by user composition and platform-specific request mechanisms. Furthermore, the single chronological holdout, overlapping test windows, limited independent training runs, and representative-window mechanism analyses constrain the scope of the current evidence. Future work can investigate more adaptive city- and zoom-level-specific spatial fusion, broader cross-city and temporal evaluation, and sparse graph learning to improve scalability.

Overall, this study demonstrates the value of combining dynamic spatial-autocorrelation guidance with geographically grounded cross-scale information exchange for multilevel virtual activity forecasting. By capturing complementary spatial dependencies while preserving the distinct semantics of tile access across zoom levels, MP-STGNet provides a foundation for understanding and predicting collective geographic information demand, with potential applications in proactive web-map service management.

**Declaration of generative AI and AI-assisted technologies**: During the preparation of this work the authors used ChatGPT (GPT 6.1 Sol) to improve the language and readability of the manuscript. After using this tool/service, the authors reviewed and edited the content as needed and take full responsibility for the content of the published article.

## Funding

This work was supported by the National Natural Science Foundation of China (Grant No. 42301485), the Hubei Provincial Postdoctoral Pioneer Talent Development Support Program, the Fundamental Research Funds for the Central Universities, the China Scholarship Council (Grant No. 202406270207 and 202106270039) and UCL Dean's Prize.

## Declaration of competing interests

No potential conflict of interest was reported by the authors.

## CRediT authorship contribution statement

**Guangsheng Dong**: Conceptualization, Methodology, Writing – original draft, Writing – review & editing, Project administration, Funding acquisition.

**Wenqing Hu**: Methodology, Formal analysis, Software, Visualization, Writing – original draft.

**Xinglei Wang**: Conceptualization, Methodology, Visualization, Writing – original draft, Funding acquisition.

**Junyuan Liu**: Data curation, Validation, Resources.

**Hongping Zhang**: Data curation, Validation.

**Changcheng Kan**: Validation, Resources.

**Tao Cheng**: Writing – review & editing, Supervision.

**Huayi Wu**: Conceptualization, Supervision, Project administration, Writing – review & editing.